\documentclass[11pt]{article}
\usepackage{comment}
\usepackage{amsthm}

\newtheorem{lemma}{Lemma}

\usepackage{float}
\usepackage[final]{acl}
\newcommand{\PooledRoutingGapRecovery}{91.8}

\usepackage{times}
\usepackage{latexsym}
\usepackage{amssymb}
\usepackage[T1]{fontenc}
\usepackage[utf8]{inputenc}
\usepackage{microtype}
\IfFileExists{inconsolata.sty}{\usepackage{inconsolata}}{}
\usepackage{tabularx}
\usepackage{amsmath,amssymb}
\usepackage{booktabs}
\usepackage{multirow}
\usepackage{placeins}
\usepackage{graphicx}
\usepackage{xcolor}
\usepackage{url}

\newcommand{\method}{BRACE-KV}
\newcommand{\Bfirst}{B_{\mathrm{first}}}
\newcommand{\Bcons}{B^\star}

\newtheorem{proposition}{Proposition}

\newcommand{\StableRequirementMin}{21.19}
\newcommand{\StableRequirementMax}{23.93}
\newcommand{\StableFullKVMin}{3.75}
\newcommand{\StableFullKVMax}{5.21}
\newcommand{\DeterministicNonmonotonicityMin}{18.83}
\newcommand{\DeterministicNonmonotonicityMax}{23.08}
\newcommand{\StableFixedNinetyUAMin}{6.57}
\newcommand{\StableFixedNinetyUAMax}{7.90}

\newcommand{\GThreeFixedKV}{97.50}

\newcommand{\GFiveLocalPersistence}{13.38}
\newcommand{\GFiveLocalPersistenceLow}{11.03}
\newcommand{\GFiveLocalPersistenceHigh}{15.71}

\newcommand{\TargetThirtyUAReduction}{20.38}
\newcommand{\TargetThirtyUAReductionLow}{19.68}
\newcommand{\TargetThirtyUAReductionHigh}{21.09}

\newcommand{\TargetCalThirtyRetention}{65.88}
\newcommand{\TargetCalOneHundredViolation}{3.96}

\newcommand{\LoggedProfilingGPUHours}{161.47}

\newcommand{\PooledCalibratedFixedSelected}{90.31}

\newcommand{\PooledCriticalSelected}{38.86}
\newcommand{\PooledCriticalUA}{8.06}

\newcommand{\PooledFixedToCriticalBudgetRatio}{2.32}
\newcommand{\PooledSettingResplitCells}{80}
\newcommand{\PooledHeldoutTargetCells}{76/80}
\newcommand{\PooledSourceRequestsPerSetting}{3,150}

\newcommand{\PooledCriticalVsFixedUADiff}{1.02}
\newcommand{\PooledCriticalVsFixedUALow}{0.20}
\newcommand{\PooledCriticalVsFixedUAHigh}{1.80}

\newcommand{\PooledCriticalVsFixedSelectedSaving}{51.45}
\newcommand{\PooledCriticalVsFixedSelectedSavingLow}{50.67}
\newcommand{\PooledCriticalVsFixedSelectedSavingHigh}{52.27}

\usepackage{cuted}
\usepackage{lipsum} 

\usepackage{adjustbox}
\newcommand{\apptabfont}{\footnotesize}
\newenvironment{apptab}
  {\apptabfont\setlength{\tabcolsep}{4pt}%
   \begin{adjustbox}{max width=\columnwidth,center}}
  {\end{adjustbox}}
\newenvironment{apptabwide}
  {\apptabfont\setlength{\tabcolsep}{5pt}%
   \begin{adjustbox}{max width=\textwidth,center}}
  {\end{adjustbox}}

\author{
  Hyunjin Yi\thanks{Equal contribution.} \quad
  Oteo Mamo\footnotemark[1] \quad
  Olga Kogiou \quad
  Guang Wang \quad
  Weikuan Yu\thanks{Corresponding author.}\\
  Department of Computer Science, Florida State University \\
  Tallahassee, FL, USA \\
  \texttt{\{hy22c, om21d, ok22b, gw22g, wyu3\}@fsu.edu}
}
\title{\method: Risk-Controlled Budget Selection for KV-Cache Compression}
\begin{document}

\maketitle
\begin{abstract}

KV-cache memory is a major bottleneck for long-context LLM inference. Most existing KV-cache compression methods assign a fixed cache budget to all requests, resulting in either \emph{overallocation}, which wastes KV cache, or \emph{underallocation}, which can cause degradation in the task performance score, a.k.a. the task score. We present \method{}, a framework that selects a cache budget for each request while controlling the probability of KV-cache underallocation. Because the task score does not always increase with a higher cache budget, \method{} defines the \emph{stable budget requirement} as the smallest cache budget from which all higher tested budgets remain within a predefined performance tolerance of the \mbox{\emph{FullKV}} \emph{score} (the task score obtained using the complete KV cache without compression). We prove that KV-cache underallocation is characterized by a single \emph{critical score} per request, enabling calibration of the decision threshold on held-out data with a high-probability guarantee over the calibration sample that the future underallocation risk does not exceed a user-specified target. Across four 8B model--backend settings on LongBench, \method{} with critical-score calibration uses the lowest mean selected budget of any calibrated policy, \PooledCriticalSelected{}\% of FullKV under the prescribed underallocation risk limit. A calibrated fixed policy subject to the same limit uses \PooledFixedToCriticalBudgetRatio{}$\times$ as much budget. A dataset-identity routing diagnostic further indicates that the critical-score policy recovers \PooledRoutingGapRecovery{}\% of the fixed-to-routing budget gap without using dataset identity at inference.
\end{abstract}

\section{Introduction}

\begin{figure}[t]
\centering
\includegraphics[width=1\columnwidth]{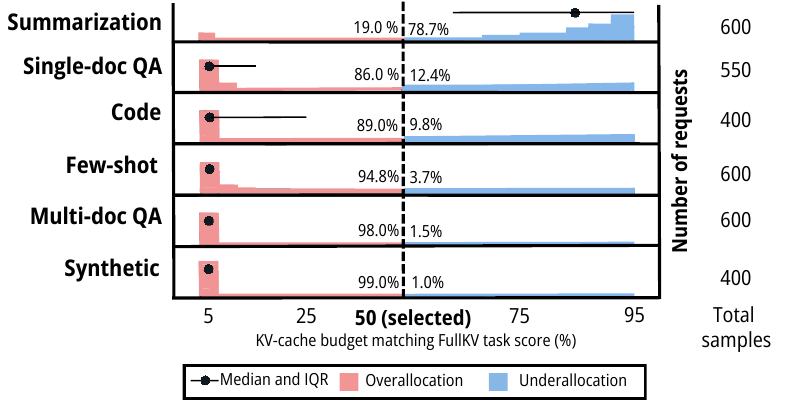}
\caption{Allocation outcomes when a 50\% KV-cache budget is selected for every request. Bar height indicates the within-category frequency at each FullKV-matching budget. The selected budget is compared with each request's requirement.
}

\label{fig:fixed_budget_misallocation}
\end{figure}

KV-cache growth consumes accelerator memory and limits the batch size and throughput~\citep{kwon2023pagedattention}. Most KV-cache compression methods optimize how a fixed budget is spent within a request, choosing which entries to retain~\citep{zhang2023h2o,li2024snapkv,jo2025fastkv} or how to split it across heads and layers~\citep{feng2024adakv,ge2023fastgen}, but assume a fixed total budget. A few predict a per-request budget heuristically~\citep{ni2026refreekv}, but offer no guarantee against underallocation. But KV-cache requirements can vary widely across requests. In 3,150 LongBench requests across six representative task categories on Llama-3.1-8B-Instruct using  FastKV, underallocation can degrade the task performance, while overallocation wastes memory (Figure~\ref{fig:fixed_budget_misallocation}).

Risk-control methods are used in the literature to calibrate decision rules on held-out data based on a target failure rate on future inputs~\citep{bates2021risk,angelopoulos2022learn}. We apply these methods to per-request budgeting and treat underallocation as the controlled failure event, which requires reducing each request to a single scalar for calibration.

\begin{figure*}[t]
\centering
\includegraphics[width=1\linewidth]{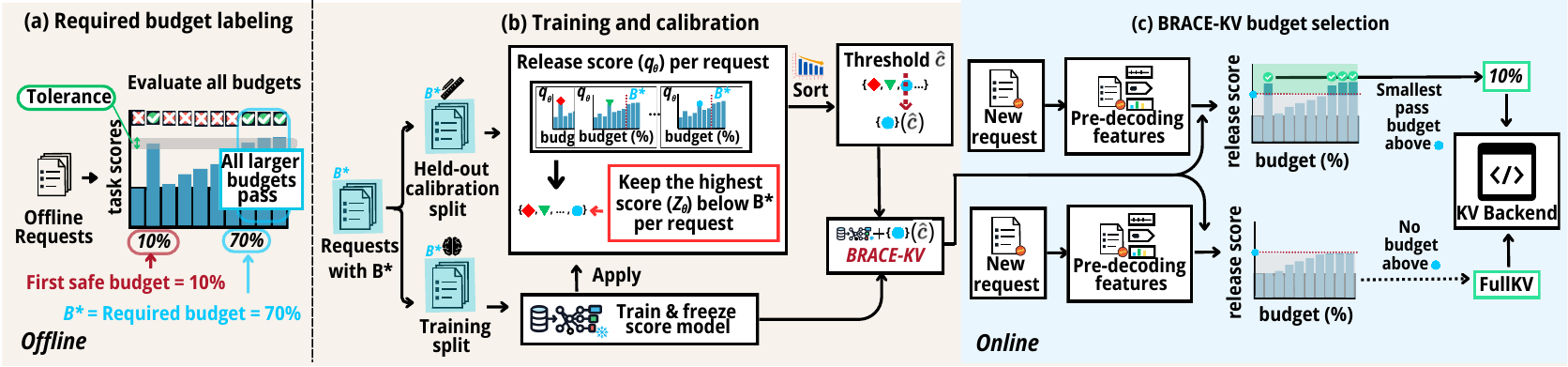}
\caption{\method{} overview. (a) An offline sweep labels each request's \emph{stable budget requirement} $\Bcons{}$. (b) A classifier assigns each candidate budget a \emph{release score} \(q_\theta\) (Section~\ref{sec:threshold_policy}). Ranking these critical scores determines the threshold \(\widehat c\). (c) Selection of the smallest budget whose release score exceeds \(\widehat c\), or FullKV. 
}

\label{fig:autobudget_overview}
\end{figure*}

We propose \method{} to select a per-request budget from a finite ordered grid while bounding the probability of underallocation. We observe that the task performance score (hereafter, task score) is not monotonic with respect to the KV-cache size: the first budget within tolerance of the FullKV score may be insufficient because a higher budget can fall outside tolerance. Therefore, \method{} defines the request's \emph{stable budget requirement} (Figure~\ref{fig:autobudget_overview}a) as the smallest budget from which all higher tested budgets stay within tolerance of the FullKV score. Task scores are available only after decoding, so budget selection cannot use them. \method{} instead trains a classifier that assigns each candidate budget a \emph{release score} using features available before decoding. At inference, the policy selects the smallest budget whose release score clears a calibrated threshold, or FullKV if none does (Figure~\ref{fig:autobudget_overview}c).  To set this threshold, each held-out request is summarized by its \emph{critical score}: the highest release score among budgets below its stable budget requirement. Ranking these critical scores yields the threshold, and Section~\ref{sec:method} proves that KV-cache underallocation occurs exactly when a request's critical score exceeds it (Figure~\ref{fig:autobudget_overview}b). 
Our contributions are as follows:

\begin{itemize}
    \setlength{\itemsep}{0.8pt}
    \setlength{\parskip}{0.5pt}
\item We formulate KV-cache budgeting as per-request selection over an ordered grid.
\item We show that KV-cache underallocation is determined by a single \emph{critical score} per request, and derive a finite-sample guarantee bounding the underallocation probability by any prescribed risk limit, with high probability over the calibration sample.
\item We test threshold recalibration with labeled target requests.
The release model and neighbor bank remain fixed (Section~\ref{sec:lodo}).
\end{itemize}

\noindent Across four 8B LongBench settings, \method{} has a mean selected budget of \PooledCriticalSelected{}\% of the \mbox{FullKV} budget, compared with \PooledCalibratedFixedSelected{}\% for the calibrated fixed policy.
\section{Preliminaries and Budget Requirement}
\label{sec:stable_budget_requirement}
\label{sec:budget_requirements}

\textbf{Setting and task scores.}
Our goal is to select a KV-cache budget for each request before decoding begins. For a language model \(M\) and a KV-cache compression backend \(C\), we first formalize the budget-selection problem. All definitions below are applied separately to each fixed model--backend pair, so we suppress \(M\) and \(C\) in the notation. 

Let \(\mathcal X\) denote the space of requests, and let $\mathcal B=\{b_1,\ldots,b_K\}, b_1<\dots<b_K=\mathrm{full}$ denote a finite ordered budget grid. For each request \(x\in\mathcal X\) and budget \(b\in\mathcal B\), let \(s_b(x)\in[0,100]\) denote the normalized task score of the output produced at budget \(b\). Let \(s_{\mathrm{full}}(x)\in[0,100]\) denote the score produced using the complete KV cache without compression (\emph{FullKV}). Higher scores indicate better task performance. Section~\ref{sec:experiments} specifies the concrete budget grid used in each experiment.

\noindent\textbf{Performance Tolerance.}
A compressed budget \(b\) is considered acceptable, or \emph{within tolerance}, for request \(x\) if its task performance score is no more than a request-dependent tolerance below the \mbox{FullKV} score. The tolerance allows negligible score drops to be treated as equivalent to the FullKV score. 
\begin{equation}
\begin{aligned}
s_{\mathrm{full}}(x)-s_b(x)&{\leq}\epsilon(x),\\
\epsilon(x)&{=}\max\{1,\,0.02\,s_{\mathrm{full}}(x)\}.
\end{aligned}
\label{eq:performance_safety}
\end{equation}
Otherwise, \(b\) is \emph{out of tolerance (OOT)}. The tolerance permits a drop of one point or \(2\%\) of the FullKV
score, whichever is larger. 
We measure how far a budget is from satisfying the performance tolerance using the \textit{performance margin}.
$
m_b(x)
=
s_{\mathrm{full}}(x)-s_b(x)-\epsilon(x).
$ Budget \(b\) is within tolerance if \(m_b(x)\leq0\), and OOT if \(m_b(x)>0.\)

Unless otherwise specified, the main analysis uses the zero-margin rule 
\(m_b(x)\leq0\). Appendix~\ref{sec:appendix_diagnostics} studies the optimistic variant \(m_b(x)\leq\zeta\) and the conservative variant \(m_b(x)\leq-\zeta\), where \(\zeta\geq0\). Task performance does not necessarily improve as the budget increases. A larger budget can be OOT even when a smaller one is within tolerance, so tolerance labels may change in either direction across budgets.

\noindent\textbf{First-safe budget and stable budget requirement.}
For each request, an \emph{offline budget sweep} evaluates every budget in \(\mathcal B\) and records whether it is within tolerance.  From these within-tolerance labels, we distinguish the \emph{first-safe budget} from the \emph{stable budget requirement}. A natural choice is the first-safe budget, the smallest budget satisfying the performance tolerance.
\begin{equation}
\Bfirst(x)
=
\min
\left\{
b\in\mathcal B:
m_b(x)\leq0
\right\},
\label{eq:first_safe_budget}
\end{equation}
However, because task scores are not monotonic, a later budget may violate the tolerance again. We therefore define the stable budget requirement.
\begin{equation}
\begin{aligned}
\Bcons(x)
=
\min\bigl\{
b\in\mathcal B:\;&
m_{b'}(x)\leq0\\[-2pt]
& 
\forall \quad b'\in\mathcal B,\ b'\geq b
\bigr\}.
\end{aligned}
\label{eq:stable_budget_requirement}
\end{equation}
Both \(\Bfirst(x)\) and \(\Bcons(x)\) are well defined. If no budget other than \(\mathrm{full}\) satisfies Equation~\eqref{eq:stable_budget_requirement}, set
\(\Bcons(x)=\mathrm{full}\). 
At or above \(\Bcons(x)\), scores may increase or decrease, but every budget remains within tolerance. Figure~\ref{fig:autobudget_overview}(a) illustrates this distinction schematically using a budget task-score curve observed for a request from the Qasper dataset, with \(\Bfirst(x)=10\%\) and \(\Bcons(x)=70\%\)~\citep{dasigi2021qasper}. Table~\ref{tab:main_stable_requirement} reports how often budget task-score curves are non-monotone.

\noindent\textbf{Budget policy and underallocation.}
A \emph{budget policy} is a map $\pi:\mathcal X\rightarrow\mathcal B$ that selects one budget before autoregressive decoding begins. The \textit{underallocation event} for request \(x\) is $\pi(x)<\Bcons(x).$ At serving time, requests are modeled as draws from a fixed \emph{deployment distribution} \(P\) over \(\mathcal X\). For a prescribed risk limit \(\alpha\), we require $\Pr_{X\sim P}
\left\{
\pi(X)<\Bcons(X)
\right\}
\leq
\alpha.$ We call the probability on the left the \emph{underallocation risk} of \(\pi\). The task scores, \(\Bfirst(x)\), and \(\Bcons(x)\) are computed offline and unavailable to the deployed policy for the current request.

\noindent\textbf{Relation to performance tolerance.}
We next relate KV-cache underallocation to the task-performance degradation that users ultimately observe.
A performance out-of-tolerance (\textit{OOT}) event for request \(x\) occurs when the selected budget reduces the score by more than $\epsilon(x)$ relative to FullKV. By the definition of \(\Bcons(x)\),
\begin{equation}
s_{\mathrm{full}}(x)-s_{\pi(x)}(x)>\epsilon(x)
\Rightarrow
\pi(x)<\Bcons(x).
\label{eq:performance_failure_implies_underallocation}
\end{equation}
The reverse need not hold because a budget below \(\Bcons(x)\) may still be within tolerance. Every OOT is an underallocation. Therefore,
$
\Pr(\text{OOT})
\leq
\Pr(\text{underallocation})
\leq
\alpha.
$

\section{Critical-Score Calibration}
\label{sec:method}

We seek a policy that selects small budgets before decoding while keeping its underallocation risk at most \(\alpha\). This section constructs a threshold-based budget policy (Section~\ref{sec:threshold_policy}), reduces underallocation to a single \emph{critical score} per request (Section~\ref{sec:critical_score_reduction}), and selects the threshold from held-out critical scores, a procedure we call \emph{critical-score calibration} (Section~\ref{sec:order_statistic_calibration}).

\subsection{Threshold-Based Budget Policy}
\label{sec:threshold_policy}

Let \(\mathcal B^-{=}\mathcal B\setminus\{\mathrm{full}\}\) denote the compressed budgets. For each request \(x\) and budget \(b\in\mathcal B^-\), we define a \emph{release score} \(q_\theta(x,b)\in\mathbb R\) as a measure of confidence that \(b\) meets the stable budget requirement of request \(x\), \(\Bcons(x)\leq b\), with larger values indicating stronger evidence. The term \emph{release} follows selective prediction~\citep{geifman2019selectivenet}: the score governs whether the policy releases the request at \(b\) rather than deferring to a larger budget. Appendix~\ref{sec:appendix_evidence_dispersion} lists the input features and the leakage controls.

Each release score is computed from features of the current request before autoregressive decoding begins. The computation of \(q_\theta(x,b)\) does not use any generated response tokens, the FullKV score \(s_{\mathrm{full}}(x)\), the compressed-budget scores \(s_b(x)\) for \(b\in\mathcal B^-\), or the stable budget requirement \(\Bcons(x)\) of the current request. Section~\ref{sec:controller_instantiation} describes how the release scores and their input features are constructed.
For a threshold \(c\in\mathbb R\cup\{-\infty,+\infty\}\), we define the \emph{eligible budgets} as
\begin{equation}
\mathcal E_c(x)
=
\left\{
b\in\mathcal B^-:
q_\theta(x,b)>c
\right\}.
\label{eq:eligible_budgets}
\end{equation}
The corresponding budget policy is
\begin{equation}
\pi_c(x)
=
\begin{cases}
\min\mathcal E_c(x),
&
\mathcal E_c(x)\neq\varnothing,\\
\mathrm{full},
&
\mathcal E_c(x)=\varnothing.
\end{cases}
\label{eq:threshold_budget_policy}
\end{equation}
Thus, \method{} selects the smallest eligible budget and selects FullKV when no compressed budget is eligible (Figure~\ref{fig:autobudget_overview}c). For the threshold policy \(\pi_c\), we denote its underallocation risk as
\begin{equation}
R(c)
=
\Pr_{X\sim P}
\left\{
\pi_c(X)<\Bcons(X)
\right\}.
\label{eq:underallocation_constraint}
\end{equation}
We seek a threshold with \(R(c)\leq\alpha\) while keeping selected budgets small. If $c_1 < c_2$, then $\mathcal{E}_{c_2}(x) \subseteq \mathcal{E}_{c_1}(x)$, which implies $\pi_{c_1}(x) \le \pi_{c_2}(x)$ and $R(c_2) \le R(c_1)$.
\subsection{Critical-Score Reduction}
\label{sec:critical_score_reduction}
Although each request has one release score for every candidate budget, calibration does not need all of them. For a given threshold, whether the policy underallocates a request is determined by the largest release score among budgets below \(B^\star(x)\).
For request \(x\), we define the \emph{critical score}
\begin{equation}
Z_\theta(x)
=
\max_{\substack{
b\in\mathcal B^-, 
b<\Bcons(x)
}}
q_\theta(x,b),
\label{eq:critical_score}
\end{equation}
with \(\max\varnothing:=-\infty\).
\begin{lemma}[Critical-score equivalence]
\label{lem:critical_score_equivalence}
For every request \(x\) and threshold \(c\),
\begin{equation}
\pi_c(x)<\Bcons(x)
\quad\Longleftrightarrow\quad
Z_\theta(x)>c.
\label{eq:critical_equivalence}
\end{equation}
\end{lemma}
This lemma shows that all candidate release scores can be replaced by a single critical score without changing the underallocation event. Underallocation occurs exactly when at least one budget below \(\Bcons(x)\) is eligible. The proof is in Appendix~\ref{sec:appendix_proof_lemma}.
\subsection{Tie-Safe Order-Statistic Calibration}
\label{sec:order_statistic_calibration}

We choose the threshold using a held-out calibration set
\(\mathcal D_{\mathrm{cal}}=(X_1,\ldots,X_{n_{\mathrm{cal}}})\), where
each \(\Bcons(X_i)\) is given by the offline budget sweep (Figure~\ref{fig:autobudget_overview}b). By
Lemma~\ref{lem:critical_score_equivalence}, underallocation occurs
exactly when \(Z_\theta(x)>c\), so calibration only needs to compare
the critical score with the threshold. Define
\(Z_i=Z_\theta(X_i)\) and let
\(Z_{(1)}\geq\cdots\geq Z_{(n_{\mathrm{cal}})}\) denote the values in
descending order.

Calibration allows only a limited number of held-out requests to exceed the threshold. Let \(\delta\in(0,1)\) be the allowed probability of miscalibration: the calibrated policy is miscalibrated if its underallocation risk exceeds \(\alpha\). We require the probability of this event, over the random calibration sample, to be at most \(\delta\).

Let \(Y_\alpha{\sim}\operatorname{Binom}(n_{\mathrm{cal}},\alpha)\) and \(\mathcal K_{\alpha,\delta}=\{k\in\{0,\ldots,n_{\mathrm{cal}}-1\}: \Pr(Y_\alpha\leq k)\leq\delta\}\). Intuitively, \(\mathcal K_{\alpha,\delta}\) collects the counts \(k\) of threshold exceedances that are improbable under the risk limit \(\alpha\).

If \(\mathcal K_{\alpha,\delta}\neq\varnothing\), set
\(k_\star=\max\mathcal K_{\alpha,\delta}\) and
\(\widehat c=Z_{(k_\star+1)}\), so that at most \(k_\star\) calibration
scores exceed \(\widehat c\). Scores equal to \(\widehat c\) are
excluded because eligibility requires \(q_\theta(x,b)>\widehat c\). If
\(\mathcal K_{\alpha,\delta}=\varnothing\), we set
\(\widehat c=+\infty\), and the policy selects FullKV for every request.

Selecting \(\widehat c=Z_{(k_\star+1)}\) depends only on the ordering of the calibration scores, so the procedure remains valid under ties and scores equal to \(-\infty\); it is a standard one-sided order-statistic construction \citep{wilks1941tolerance,bates2021risk}. Combined with Lemma~\ref{lem:critical_score_equivalence}, this construction yields the underallocation bound stated in Proposition~\ref{prop:critical_score_pac}.

\begin{proposition}[Underallocation control] \label{prop:critical_score_pac} Let $\mathcal D_{\mathrm{tr}}$ denote the training data, and let $ \mathcal D_{\mathrm{cal}} {=} (X_1,\ldots,X_{n_{\mathrm{cal}}}) $ be a calibration sample independent of \(\mathcal D_{\mathrm{tr}}\), with $ X_1,\ldots,X_{n_{\mathrm{cal}}} \overset{\mathrm{i.i.d.}}{\sim}P. $ Conditional on \(\mathcal D_{\mathrm{tr}}\), assume that the budget grid and the scoring rule \(q_\theta\), including all fitted parameters, preprocessing procedures, feature definitions, the neighbor bank, and auxiliary data constructed from the training set, are fixed before the calibration sample is observed. Let \(X\sim P\) be a future request independent of \(\mathcal D_{\mathrm{tr}}\) and \(\mathcal D_{\mathrm{cal}}\), and let \(R(c)\) denote the risk over this future request. Critical scores may be tied or equal to \(-\infty\). Then,
conditional on \(\mathcal D_{\mathrm{tr}}\), the calibrated threshold
\(\widehat c\) satisfies
$
\Pr_{\mathcal D_{\mathrm{cal}}}
\left\{
R(\widehat c)>\alpha
\right\}
\leq
\delta.
$
\end{proposition} The proof is in Appendix~\ref{sec:appendix_proofs}.

\noindent\textbf{Scope of guarantee and relation to CRC.}
Proposition~\ref{prop:critical_score_pac} is a probably approximately correct (PAC) guarantee: with probability at least \(1-\delta\) over the calibration sample, the selected budget falls below the stable budget requirement for at most an $\alpha$ fraction of future requests drawn from $P$. We call this method Critical-score PAC. Conformal risk control (CRC) instead controls the expected loss over both the calibration sample and a new test request, assuming exchangeable calibration and test data, a bounded, right-continuous loss nonincreasing in the tuning parameter, and an attainable target risk level \citep{angelopoulos2024conformal}. Appendix~\ref{sec:secondary_calibration} gives a separate underallocation guarantee for each request type specified before calibration; if the request distribution changes or the request types are chosen after examining the results, a new independent calibration sample is required (Section~\ref{sec:lodo}).

\subsection{Training the Release-Score Models}
\label{sec:controller_instantiation}

The offline budget sweep provides the stable budget requirement \(\Bcons(x)\) for each training request \(x\). For each compressed budget \(b\in\mathcal B^-\), define the binary training label
\begin{equation}
y_b(x)
=
\mathbf 1
\left\{
\Bcons(x)\leq b
\right\}.
\label{eq:cumulative_budget_label}
\end{equation}
The label \(y_b(x)=1\) means that budget \(b\) meets or exceeds the stable budget requirement for request \(x\). We train \(q_\theta(x,b)\) to predict this label.
The critical-score equivalence holds for any release scores, and
Proposition~\ref{prop:critical_score_pac} needs them neither to be probabilities nor nondecreasing in the budget, provided the scoring rule is fixed before calibration; a running-maximum projection enforcing monotonicity changes neither $\pi_c(x)$ nor $Z_\theta(x)$.

\noindent\textbf{Release classifier.}
We train one logistic regression model for each compressed budget. Each model predicts the label in Equation~\eqref{eq:cumulative_budget_label}. The release classifier uses numeric prompt features. These features describe prompt length, token counts, prompt structure, lexical locality, and evidence dispersion. The classifier does not use dataset identifiers.

\noindent\textbf{Local-evidence release classifier.}
RC+local predicts the same labels \(y_b(x)\) but adds features from similar training requests \(x'\), retrieved from a neighbor bank built only from training requests. Calibration and test requests are never added to the bank, and each training request is excluded from its own neighbor set. For each budget \(b\in\mathcal B^-\), the added features include the fraction of retrieved neighbors \(x'\) satisfying \(\Bcons(x')\leq b\), summaries of the neighbors' stable budget requirements \(\Bcons(x')\), and neighbor-distance and local-density statistics. Appendix~\ref{sec:appendix_evidence_dispersion} details the feature construction and leakage controls~\citep{cover1967nearest}.

The scoring rule \(q_\theta\), its feature definitions, and the neighbor bank are fixed before the calibration sample \(\mathcal D_{\mathrm{cal}}\) is observed. For each calibration request \(X_i\), the offline value \(\Bcons(X_i)\) is used only to compute \(Z_\theta(X_i)\) and select \(\widehat c\). The corresponding values for held-out test requests are used only for evaluation. Thus, calibration selects only \(\widehat c\), satisfying the fixed-before-calibration assumption of Proposition~\ref{prop:critical_score_pac}.
At deployment, the policy computes features available before decoding (including one neighbor-bank lookup for RC+local), evaluates $q_\theta(x,b)$ for all $b \in \mathcal{B}^-$, and returns $\pi_{\widehat{c}}(x)$ before decoding.
\subsection{Joint Underallocation and 10-Point Excess-Loss Constraints}
\label{sec:selected_excess_drop}

This section develops a calibration procedure that limits both the frequency of underallocation and the frequency of large task-score drops. Proposition~\ref{prop:critical_score_pac} controls underallocation risk, but not the resulting task-score loss. For a threshold \(c\), define the excess loss at the selected budget by
\begin{equation}
\begin{aligned}
L_c(x)=
\left[m_{\pi_c(x)}(x)\right]_+
\end{aligned}
\label{eq:selected_excess_loss}
\end{equation} 
Here, \([u]_+=\max\{u,0\}\), and $m_{\pi_c(x)}(x)=s_{\mathrm{full}}(x)-s_{\pi_c(x)}(x)-\epsilon(x)$. Thus, \(L_c(x)\) is the amount by which the selected output's score drop exceeds \(\epsilon(x)\).

A 10-point excess-loss event occurs when \(L_c(x){>}10\), with risk \(T_{10}(c)=\Pr_{X\sim P}\{L_c(X)>10\}\), and the joint calibration requires \(R(c)\leq\alpha\) and \(T_{10}(c)\leq\beta\). The second constraint limits the probability of a 10-point excess-loss event, but it does not bound \(L_c(X)\) when such an event occurs.

As \(c\) increases, the selected budget never decreases, but the selected task score need not improve; hence \(T_{10}(c)\) need not be monotone, and the critical-score order-statistic method cannot be used. We instead use learn-then-test (LTT) to calibrate both constraints over a prespecified finite threshold set \(\Lambda\) \citep{angelopoulos2022learn,angelopoulos2024conformal}. FS-LTT denotes its fixed-sequence variant~\citep{wiens2003fixed}.

For each \(c{\in}\Lambda\), we compute Bonferroni-adjusted Clopper--Pearson upper confidence bounds for \(R(c)\) and \(T_{10}(c)\). The bounds hold simultaneously with probability at least \(1-\delta\)~\citep{clopper1934confidence,dunn1961multiple}. Among thresholds whose bounds satisfy both risk limits, we select the one with the smallest calibration-set mean budget. Because the bounds are simultaneous, this selection preserves the confidence guarantee. If no threshold passes, no compressed threshold is certified and the policy uses FullKV for every request. Grid CP denotes this grid-based Clopper--Pearson calibration restricted to the underallocation risk limit \(R(c)\leq\alpha\) alone. Appendix~\ref{sec:secondary_calibration} gives the complete loss definitions, the threshold set \(\Lambda\), and the confidence allocation; Section~\ref{sec:experiments} specifies the experimental data splits.

\section{Performance Evaluation}
\label{sec:experiments}

We evaluate \method{} using two language models, Llama-3.1-8B-Instruct \citep{grattafiori2024llama3} and Ministral-8B-Instruct-2410 \citep{mistral2024ministral8bmodelcard}, with two KV-cache compression backends, FastKV~\citep{jo2025fastkv} and SnapKV~\citep{li2024snapkv}. We also use 16 English LongBench tasks \citep{bai2023longbench}, \PooledSourceRequestsPerSetting{} unique requests per setting, and the budget grid \(\mathcal B{=}\{5,10,\ldots,95,\mathrm{full}\}\). For each of four model--backend settings, the 3{,}150 requests are divided into 60\% training, 20\% calibration, and 20\% test sets over 20 seeded random splits, yielding 80 cells.

\noindent\textbf{Calibration methods and risk settings.}
We calibrate each cell independently with underallocation risk limit $\alpha{=}0.10$ and miscalibration probability $\delta{=}0.05$ (Section~\ref{sec:order_statistic_calibration}). Joint calibration additionally requires $T_{10}(c){\leq}\beta$ with $\beta{=}0.02$.

\noindent\textbf{Evaluation metrics.}
We report the mean selected budget, underallocation rate (UA), OOT rate, 10-point excess-loss rate ($L{>}10$), and P95/P99 task-score drops. Where reported, pointwise 95\% confidence intervals are computed from 2{,}000 paired bootstrap draws stratified by dataset and clustered by unique request~\citep{efron1994bootstrap}.

\subsection{Budget requirements and scores}

\begin{table}[!htbp]
\centering
\scriptsize
\setlength{\tabcolsep}{3.2pt}
\resizebox{\columnwidth}{!}{%
\begin{tabular}{@{}lrrrr@{}}
\toprule
Setting & Mean $B^\star$ & \begin{tabular}[b]{@{}r@{}}$B^\star{=}$\\FullKV\end{tabular} & \begin{tabular}[b]{@{}r@{}}Non-monotone\\curve\end{tabular} & \begin{tabular}[b]{@{}r@{}}Fixed90\\underallocation\end{tabular} \\
\midrule
Llama+FastKV & 23.39 & 4.60 & 22.00 & 7.56 \\
Llama+SnapKV & 23.93 & 4.35 & 23.08 & 7.30 \\
Ministral+FastKV & 21.63 & 5.21 & 20.10 & 7.90 \\
Ministral+SnapKV & 21.19 & 3.75 & 18.83 & 6.57 \\
\bottomrule
\end{tabular}%
}
\vspace{-0.5pc}
\caption{$B^\star$ on the dense LongBench budget grid. Values are percentages and describe offline quantities, not deployment-time policy results.}
\label{tab:main_stable_requirement}
\end{table}
\vspace{-0.2pc}
Across settings, mean \(B^\star\) ranges from \StableRequirementMin{} to \StableRequirementMax{}\%, and \DeterministicNonmonotonicityMin{} to \DeterministicNonmonotonicityMax{}\% of requests have a task score that decreases at least once as budget increases (Table~\ref{tab:main_stable_requirement}). Although only \StableFullKVMin{}--\StableFullKVMax{}\% require FullKV, Fixed90 underallocates \StableFixedNinetyUAMin{}--\StableFixedNinetyUAMax{}\%, showing that a large fixed budget does not cover all requests. Policies trained on the first-safe budget underallocate more often than those trained on \(B^\star\). Among the 800 requests selected for deterministic non-monotonicity, \GFiveLocalPersistence{}\% (95\% CI: [\GFiveLocalPersistenceLow{}, \GFiveLocalPersistenceHigh{}]) show persistent local non-monotonicity in the five-seed diagnostic (Appendix Table~\ref{tab:seed_perturbation}). These results motivate the stable budget requirement. 

\subsection{Underallocation Control and KV-Cache Budget Trade-offs}
\label{sec:results_calibration}

\vspace{-0.5pc}
\begin{table}[t]
\vspace{-0.5pc}
\centering
\scriptsize
\setlength{\tabcolsep}{1pt}
\begin{tabular}{@{}lrrrrr@{}}
\toprule
Policy & Budget & UA & OOT & $L>10$ & P99 drop \\
\midrule

\multicolumn{6}{@{}l}{\textit{Reference policies and offline diagnostic}} \\

Offline $B^\star$
& 22.66 & 0.00 & 0.00 & 0.00 & 0.85 \\
Fixed80 & 80.00 & 10.98 & 7.28 & 0.61 & 7.41 \\
Calibrated fixed
& 90.31 & 7.04 & 5.76 & 0.50 & 7.52 \\

Scalar+local PAC
& 54.28 & 6.90 & 4.95 & 1.40 & 16.41 \\

Length-only
& 67.86 & 8.06 & 5.72 & 1.87 & 18.76 \\
Joint-calibrated fixed
& 96.63 & 2.75 & 2.56 & 0.13 & 2.56 \\
\midrule
\multicolumn{6}{@{}l}{\textit{\method{} policies}} \\
Grid CP & 43.47 & 6.07 & 4.63 & 2.38 & 34.21 \\
FS-LTT  & 39.29 & 7.86 & 6.04 & 2.96 & 38.15 \\
Critical-score PAC
& 38.86 & 8.06 & 6.17 & 3.05 & 39.14 \\

Joint-calibrated ($\beta {=}.02$)
& 77.42 & 0.72 & 0.55 & 0.35 & 1.64 \\

\bottomrule
\end{tabular}
\vspace{-0.5pc}
\caption{Pooled LongBench results. UA denotes the underallocation rate.
P99 denotes task-score drop relative to FullKV, and other values are percentages. \(B^\star\) is unavailable at deployment. Additional pooled results appear in Appendix Table~\ref{tab:pooled_full_comparison}. 
}
\label{tab:pooled_main_comparison}
\vspace{-0.5pc}
\end{table}
Across the \PooledSettingResplitCells{} cells, the critical-score policy has a mean selected budget of \PooledCriticalSelected{}\% of FullKV and a mean held-out UA of \PooledCriticalUA{}\% (Table~\ref{tab:pooled_main_comparison}; respective between-cell SDs are 3.00 and 1.28 in Appendix Table~\ref{tab:pooled_full_comparison}). Its held-out UA is at most \(10\%\) in \PooledHeldoutTargetCells{} cells, consistent with Proposition~\ref{prop:critical_score_pac}. The length-only policy uses 29.00 percentage points more budget, while the intervals for its held-out UA and OOT differences from the critical-score policy include zero. The critical-score policy remains 16.20 percentage points above the held-out \(B^\star\) (95\% CI: \([15.37,17.02]\); Appendix Table~\ref{tab:pooled_additional_diagnostics}).

Within each cell, the calibrated fixed policy assigns one budget to all requests. Relative to this policy, critical-score calibration reduces the mean selected budget by \PooledCriticalVsFixedSelectedSaving{} percentage points (\(95\%\) CI: \([\PooledCriticalVsFixedSelectedSavingLow{}, \PooledCriticalVsFixedSelectedSavingHigh{}]\)) but increases the mean held-out UA by \PooledCriticalVsFixedUADiff{} percentage points (\(95\%\) CI: \([\PooledCriticalVsFixedUALow{}, \PooledCriticalVsFixedUAHigh{}]\)). The critical-score policy has the lowest mean selected budget among the displayed policies, whereas Scalar+local PAC and Grid CP trade higher budgets for lower observed UA. It also has a larger P99 score drop than the calibrated fixed policy and Grid CP; no policy is best on every reported outcome (Table~\ref{tab:pooled_main_comparison}).

\noindent\textbf{Source of efficiency.}
We compare the critical-score policy with a router that uses dataset identity. Dataset identity is unavailable at deployment and undefined for unseen workloads. The router selects 34.26\% of FullKV on average, whereas the critical-score policy selects \PooledCriticalSelected{}\% without using dataset identity at inference. The critical-score policy therefore recovers \PooledRoutingGapRecovery{}\% of the budget gap between the calibrated fixed policy and the router. In a within-dataset permutation control that preserves the mean budget, the original assignments lower the UA by only 0.17 percentage points and do not consistently improve OOT, $L{>}10$, or tail score drops. The routing and permutation results indicate that most of the budget reduction tracks workload differences across datasets captured by features available before decoding (Appendix~\ref{sec:secondary_calibration}, Tables~\ref{tab:dataset_routing} and~\ref{tab:permutation_control}).

These diagnostics describe the current release scores, not the per-request formulation itself. Proposition~\ref{prop:critical_score_pac} applies to any release-score model fixed before calibration. An updated model retains the same guarantee when its threshold is calibrated on an independent sample.

\noindent\textbf{Comparison with ReFreeKV.}
We use the same all-layer KV-retention accounting on matched requests. At two operating points per model, the critical-score policy retains less KV than ReFreeKV and has lower point estimates of OOT and $L{>}10$ in all four pairs (Appendix Table~\ref{tab:refreekv_stored_points}(a)). Its P99 drop is lower in three of four; the exception is Ministral at $\alpha{=}.05$ versus $T{=}.01$ (13.25 vs.\ 9.72). The paired intervals exclude zero for retention in all four pairs and for OOT in three, and every P99 interval includes zero (Appendix Table~\ref{tab:refreekv_paired_differences}). At $\alpha{=}.02$, a compressed threshold is certified in every split for both models; for Ministral, the critical-score policy then retains 31.8 percentage points less KV than ReFreeKV at $T{=}.01$ and has lower OOT and $L{>}10$, while the P99 interval includes zero. Operating points are paired by order rather than matched on retention, so we claim neither retention matching nor Pareto dominance. Appendix~\ref{sec:appendix_refreekv} reports the paired intervals and protocol checks.

\subsection{Underallocation Control on New Datasets }
\label{sec:lodo}
We test workload shift with leave-one-dataset-out (LODO) evaluation.
In the zero-shot LODO evaluation, no requests from the new dataset are used to fit the release-score models, build the neighbor bank, or recalibrate the threshold. Across the zero-shot LODO evaluations, prompt-only RC achieves the lowest average UA among the three release-score models. However, its average rate of \(11.32\%\) remains above the \(10\%\) risk limit, and none of the three models keeps underallocation at or below the risk limit (Appendix Table~\ref{tab:lodo_score_models}). Without target labels, estimated density-ratio weighting~\citep{tibshirani2019conformal} lowers the zero-shot RC+local UA from 22.72\% to 20.65\%, still above the 10\% risk limit, while increasing the mean selected budget by 3.52 percentage points. Source and target prompts are nearly separable (median domain AUC 0.979), leaving little overlap; the estimated ratios do not inherit the exact known-ratio guarantee (Appendix Table~\ref{tab:weighted_lodo}). We next test threshold recalibration with labeled target requests.

For the recalibration experiments, the RC+local release-score model and neighbor bank trained on the source datasets remain fixed. Only the decision threshold \(\widehat c\) is recalibrated using requests from the new dataset. Compared with the zero-shot RC+local baseline, recalibrating with \(30\) requests reduces the UA by \TargetThirtyUAReduction{} percentage points (95\% CI: [\TargetThirtyUAReductionLow{}, \TargetThirtyUAReductionHigh{}]) while selecting \TargetCalThirtyRetention{}\% of the FullKV budget on average. Using \(100\) calibration requests, the policy selects \(53.76\%\) of the FullKV budget on average and has a UA of \TargetCalOneHundredViolation{}\% (Appendix Table~\ref{tab:target_calibration}). After recalibration, the reported mean UA is below 10\%. The model and neighbor bank remain fixed. The mean selected budget is higher than that of the zero-shot policy. Proposition~\ref{prop:critical_score_pac} assumes that calibration and future requests follow the same distribution. The LODO tests do not extend this guarantee to unseen distributions. A descending scan stops once \(B^\star\) is identified, saving 15.81\% of evaluations.

\subsection{Underallocation and Excess-Loss Trade-off}

\begin{figure}[t]
\centering
\includegraphics[width=1\linewidth]{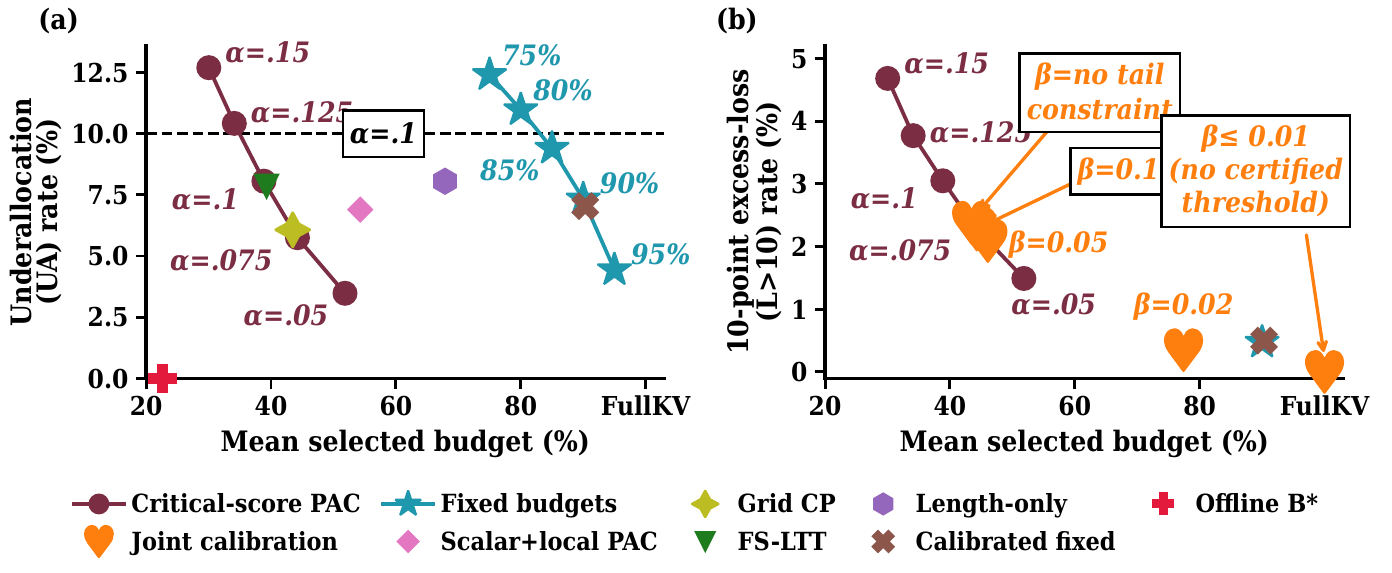}\caption{Operating-point frontier.
(a) Mean selected budget versus held-out UA across risk limits \(\alpha\). (b) Mean selected budget versus the 10-point excess-loss rate under joint calibration across excess-loss limits \(\beta\).
}
\label{fig:budget_tradeoff}
\end{figure}
At $\alpha{=}0.10$, critical-score calibration and Grid CP use less budget than Fixed90 but have higher 10-point excess-loss rates, so underallocation control alone does not control large score drops.  
Under the same joint risk limits $(\alpha,\beta)=(.10,.02)$, \method{} reduces the mean selected budget by 19.20 percentage points relative to the jointly calibrated fixed policy (95\% CI: [18.61, 19.81]). Critical-score calibration at $\alpha=.05$ also uses less budget than Fixed95 at a lower observed UA (51.84\% at 3.47\% UA versus 95\% at 4.43\%; Figure~\ref{fig:budget_tradeoff}). Prescribing $(\alpha,\beta)$ thus selects an operating point along the frontier rather than committing to a single trade-off.

Under the reported protocol, the smallest attainable one-sided Clopper--Pearson upper bound is 1.30\%, so no compressed threshold can be certified at $\beta\in\{.005,.01\}$ even with zero excess-loss events. At $\beta=.02$, a compressed threshold is certified in all 80 cells (Appendix Table~\ref{tab:joint_beta_feasibility}). Appendix~ \ref{sec:joint_operating_point_diagnostics} reports the remaining comparisons.

\noindent\textbf{Memory, Throughput, and Scale Replication.} 
Across 4,952 static measurements at batch size one on models from 8B to 70B, FastKV's configured budget matches KV retention measured from tensor bytes and allocated bytes after prefill (Appendix Table~\ref{tab:g1_fastkv_accounting}(b)). This audit does not measure peak memory or batched execution and does not cover SnapKV. At batch size 16 on a B200 GPU, we apply the critical-score policy's rounded mean selected budget uniformly to all requests (Table~\ref{tab:homogeneous_mean_budget_microbenchmark}); raw decode throughput is \(2.07\)--\(2.42\times\) that of Fixed90, and peak GPU memory is \(24.4\)--\(38.8\)\% lower. The complete CPU controller takes a median of \(10.20\)--\(10.29\)\,ms per request at batch size one.
\begin{table}[t]
\centering
\scriptsize
\setlength{\tabcolsep}{3.2pt}

{\bfseries (a) Direct GPU measurements at batch size 16\par}
\par\vspace{2pt}

\begin{tabular}{@{}lrrr@{}}
\toprule
Configuration
& \shortstack{Budget}
& \shortstack{Decode tok/s}
& \shortstack{Peak GPU mem.\ (GiB)} \\
\midrule
\multicolumn{4}{@{}l}{\textit{Llama-3.1-8B + FastKV}} \\
Critical-score proxy
& 40 & 290.51 & 95.23 \\
Fixed90
& 90 & 140.24 & 125.94 \\
Calibrated fixed
& 91 & 139.81 & 127.02 \\
\midrule
\multicolumn{4}{@{}l}{\textit{Ministral-8B + FastKV}} \\
Critical-score proxy
& 36 & 83.74 & 90.84 \\
Fixed90
& 90 & 34.64 & 148.47 \\
Calibrated fixed
& 92 & 33.92 & 151.43 \\
\bottomrule
\end{tabular}
\par\vspace{4pt}
{\bfseries (b) Direct CPU controller measurement\par}
\vspace{2pt}

\begin{tabular}{@{}lrr@{}}
\toprule
Setting
& \shortstack{Median latency\\(ms/request)}
& \shortstack{Neighbor bank\\(MiB)} \\
\midrule
Llama+FastKV
& 10.201 & 0.332 \\
Ministral+FastKV
& 10.287 & 0.332 \\
\bottomrule
\end{tabular}

\caption{FastKV GPU measurements and CPU controller measurements. Panel (a) uses one KV budget for all requests. It reports decode throughput and peak allocated GPU memory. Panel (b) reports CPU controller latency at batch size one. Panel (a) does not execute the budget policy for each request.}
\label{tab:homogeneous_mean_budget_microbenchmark}
\end{table}

\noindent\textbf{Continuous batching.} We evaluate RECOMP~\cite{xu2024recomp} with vLLM continuous batching on one B200 GPU. The model is Llama-3.1-8B-Instruct. RECOMP compresses each input before it enters vLLM, so each request keeps its own input budget. The budgets come from a separate release-score model for RECOMP word budgets that uses numeric prompt features without dataset identity (Appendix~\ref{sec:recomp_protocol}); its mean input budget is 80.28\%, and 76.19\% of requests keep the full input. Fixed90 keeps 90\% of the context words for every request. Table~\ref{tab:recomp_serving} compares the two. At 4 requests/s, BRACE-KV provides \(1.21\times\) the throughput of Fixed90. Mean TTFT decreases by a factor of \(8.50\). Under burst arrivals, BRACE-KV provides \(1.50\times\) the throughput, but its mean ITL is \(1.06\times\) that of Fixed90. At lower arrival rates, both policies have the same observed throughput.  TTFT excludes controller and preprocessing time. We did not score the generated outputs. These runs do not establish a calibration guarantee for RECOMP. A replay that applies the main policy's per-request budgets through prompt truncation, a proxy for KV retention, also improves throughput and TTFT over Fixed90 (Appendix Table~\ref{tab:headtail_serving}). Appendix~\ref{sec:recomp_protocol} gives the execution settings.

We chose the critical-score and FS-LTT configurations after the 8B study and kept them unchanged during the five 70B evaluation tasks. Both policies retain about \(36\%\) of the KV cache, while the calibrated fixed policy uses \GThreeFixedKV{}\% at a lower UA. The small paired differences support replication at 70B without showing that either calibration method is consistently better (Appendix Table~\ref{tab:g3_70b_replication}). Appendix~\ref{sec:appendix_replications} provides analyses of model scale, KV-cache backends, and weighting schemes.

\begin{table}[!t]
\centering
\setlength{\tabcolsep}{4pt}
\resizebox{\columnwidth}{!}{%
\begin{tabular}{@{}lrrrr@{}}
\toprule
Arrival
& \shortstack{Throughput\\(req/s)}
& \shortstack{Mean TTFT\\(s)}
& \shortstack{p99 TTFT\\(s)}
& \shortstack{Mean ITL\\(ms)} \\
\midrule
Burst
& 3.36 / 5.02
& 552.01 / 370.25
& 1106.90 / 743.75
& 238.35 / 253.00 \\
0.5 req/s
& 0.49 / 0.49
& 0.30 / 0.14
& 3.38 / 0.86
& 6.29 / 5.80 \\
1 req/s
& 0.98 / 0.98
& 0.72 / 0.16
& 15.64 / 1.09
& 9.21 / 8.06 \\
4 req/s
& 3.23 / 3.91
& 107.53 / 12.66
& 208.53 / 49.83
& 158.77 / 136.80 \\
\bottomrule
\end{tabular}%
}
\caption{RECOMP with vLLM continuous batching on one B200 GPU.
Each entry shows Fixed90 / BRACE-KV.
TTFT denotes time to first token, and ITL denotes inter-token latency.
TTFT excludes controller and preprocessing time.
We did not score the generated outputs.}
\label{tab:recomp_serving}
\end{table}

\section{Related Work}

\textbf{Adaptive cache allocation.}
Most KV-cache methods optimize token, head, or layer retention under a specified cache budget \citep{jo2025fastkv,li2024snapkv,zhang2023h2o,feng2024adakv,ge2023fastgen,cai2024pyramidkv,zhou2024dynamickv,xiao2024duoattention}. KV quantization \citep{liu2024kivi,hooper2024kvquant} and streaming retention of attention sinks and recent tokens \citep{xiao2023streamingllm} reduce memory along orthogonal axes. RECOMP compresses retrieved documents before they are passed to the language model~\citep{xu2024recomp}. GVote and ReFreeKV adapt cache size to each input without a manually specified request budget \citep{tang2025gvote,ni2026refreekv}. In contrast, \method{} selects a request budget from an ordered grid and calibrates its underallocation risk. Our comparisons cover stored ReFreeKV operating points and budget selection over AdaKV's native cap grid. They do not establish general dominance over adaptive KV-cache methods. 

\noindent\textbf{Decision and selection risk.} Selective prediction and learning to defer trade coverage for predictive reliability~\citep{chow1970optimum,geifman2019selectivenet,madras2018learning}. Conformal decision theory calibrates downstream decisions \citep{lekeufack2024conformaldecision}, while conformal selection studies inference after selecting cases \citep{bao2024selective}. In NLP, conformal methods have been used to control the factuality of LLM generations \citep{quach2023conformal,mohri2024conformal,rubashevskii2026adaptive,wang2026itcr,chen2026conformalfactuality}; we instead apply distribution-free risk control to a pre-decoding resource-allocation decision over ordered budget actions, with underallocation relative to \(\Bcons\) as the controlled event.

\noindent\textbf{Calibration over ordered actions.}
Risk control and learn-then-test methods provide general calibration tools \citep{angelopoulos2021gentle,bates2021risk,angelopoulos2022learn, angelopoulos2024conformal}. Our critical-score reduction makes a classical one-sided tolerance limit \citep{wilks1941tolerance} applicable to per-request budget selection. The FS-LTT method instead traverses a prespecified discrete threshold sequence in fixed order \citep{wiens2003fixed}.

\section{Conclusion}
\label{sec:conclusion_end}

We presented \method{} for selecting per-request KV-cache budgets from an ordered grid using \emph{release scores} and a calibrated threshold. We find that (1) each request reduces to a single \emph{critical score}, yielding finite-sample control of underallocation risk when calibration and future requests are i.i.d.; (2) across four 8B model--backend settings, the calibrated fixed and length-only policies use $2.32\times$ and $1.75\times$ as much budget as critical-score calibration, which does not by itself control severe score losses; (3) adding a joint constraint costs about 2.0$\times$ that budget but cuts the 10-point excess-loss rate and P99 score drop by 8.8$\times$ and 23.9$\times$. These results show that calibrated budget selection is key to balancing memory use and task-score risk under explicit risk limits. On LongBench, most savings track between-dataset workload structure captured without observing dataset identity at inference.

\section*{Acknowledgments}

This work is enabled by a seed grant of AWS computing credits from Florida State University. This work is also supported in part by the National Science Foundation award 2403089, and has used the NoleLand facility that is funded by the U.S. National Science Foundation grant CNS-1822737.
Following the ACL policy on generative AI assistance, we used assistants based on large language models in a limited supporting role during the preparation of this work. Their use was limited to language editing, paragraph organization, \LaTeX{} formatting, and auxiliary coding tasks such as evaluation scripts, plotting, and debugging. The authors developed the method, designed the experimental protocol, conducted the analysis, and interpreted the results. AI assistants were not used to originate the core method or scientific claims. The authors reviewed and verified all text and code produced with AI assistance, as well as all reported results, and take full responsibility for the final manuscript.

\section{Limitations}
\label{sec:limitations}

All guarantees in this paper are defined with respect to the task score $s_b(x)$. The stable budget requirement depends on the task scores, tolerance, and tested budget grid, so it is not semantic ground truth. We do not define the guarantee using LLM-judge labels because the evaluator audit finds them unreliable under both protocols (Appendix~\ref{sec:judge_audit}). Proposition~\ref{prop:critical_score_pac} assumes that calibration and future requests are i.i.d.\ from \(P\). LongBench requests are not guaranteed to be independent, and request-level splitting may place related requests across partitions, so the empirical protocol does not establish this assumption. The guarantee provides marginal rather than dataset-specific control and does not cover distribution shift: the zero-shot LODO underallocation rate exceeds the risk limit (Section~\ref{sec:lodo}). Critical-score calibration controls underallocation risk but not the magnitude of the resulting score drop (Table~\ref{tab:pooled_main_comparison}). The joint procedure in Section~\ref{sec:selected_excess_drop} also controls the probability of a 10-point excess-loss event at a substantially higher mean selected budget, but it does not bound the drop magnitude when such an event occurs. Most experiments use English LongBench with two 8B models and two KV-cache backends. The 24B/FastKV evaluation is limited to a context length of 32k tokens, and the 70B/FastKV evaluation covers only five tasks. All-layer KV retention is validated only for FastKV. Table~\ref{tab:homogeneous_mean_budget_microbenchmark} uses one budget for all requests. It does not evaluate per-request budget execution. The RECOMP runs evaluate per-request input budgets from a separate word-budget policy under continuous batching. Their TTFT excludes controller and preprocessing time. We did not score the generated outputs. We did not vary the training and calibration split, so the calibration-size analysis in Appendix Table~\ref{tab:joint_beta_feasibility} is analytic. The routing and permutation diagnostics (Appendix~\ref{sec:secondary_calibration}, Tables~\ref{tab:dataset_routing} and~\ref{tab:permutation_control}) show that most of the budget reduction reflects between-dataset workload structure. The dataset-identity router has a mean selected budget of 34.26\%. \method{} recovers 91.8\% of the budget gap between the calibrated fixed policy and this router without observing dataset identity. This identity is unavailable at deployment and undefined for unseen workloads. On a homogeneous single-task workload, the selected budgets concentrate and the policy approaches a well-chosen fixed budget. These diagnostics concern the source of the budget reduction; Proposition~\ref{prop:critical_score_pac} itself is unaffected. 

\bibliography{custom}

\clearpage

\appendix
\section{Reproducibility and Artifacts}
\label{sec:appendix_repro}
We release the deployed budget policy code, \(\Bcons\) values, task-score tables, prediction tables, split manifests, and frozen release-score checkpoints under the MIT License at \url{https://github.com/Americanmon/brace-kv}. The code is also available as supplementary software with this paper in the ACL Anthology. The release contains no benchmark prompt text or model weights. Its scripts regenerate every reported table and Figures~\ref{fig:budget_tradeoff} and~\ref{fig:refreekv_overlay} from the stored results without a GPU, except the KV-byte audit in Table~\ref{tab:g1_fastkv_accounting}(b), which measured the budgets of an earlier release-score model.
All deployed budget policy results use fixed request IDs and recorded train/calibration/test split seeds.  LongBench, RULER, Llama-3.1-8B-Instruct, Ministral-8B-Instruct-2410, Mistral-Small-24B-Instruct-2501, and Llama-3.3-70B-Instruct are used under their respective benchmark licenses and model cards~\citep{bai2023longbench,hsieh2024ruler,grattafiori2024llama3,mistral2024ministral8bmodelcard,mistral2025mistralsmall24bmodelcard,meta2024llama33modelcard}.
The four dense 8B sweeps contain 252,000 rows for request and budget pairs.  Their logged request-level generation times total \LoggedProfilingGPUHours{} GPU hours, excluding model loading, queueing, failed jobs, and overlap across jobs.  The offline sweeps and policy evaluations were run on NVIDIA B200 GPUs, and the microbenchmark with batch size 16 used a single B200 GPU.  We report the total GPU hours only to document the offline profiling cost, not as an end-to-end runtime measure or to estimate when savings during serving would offset that cost. The audit using LLM judges used the same GPU type. The Llama-3.3-70B judge~\citep{meta2024llama33modelcard} ran on two B200 GPUs, and the Mistral-Small-24B judge~\citep{mistral2025mistralsmall24bmodelcard} ran on one B200 GPU. Neither configuration used CPU offloading. The AB/BA protocol and the protocol that averages both presentation orders and allows ties used the same configuration.
\section{Proofs}
\label{sec:appendix_proofs}

\label{sec:appendix_proof_lemma}
\begin{proof}[Proof of Lemma~\ref{lem:critical_score_equivalence}]
If \(Z_\theta(x)>c\), some budget below \(\Bcons(x)\) is eligible, so the smallest eligible budget is also below \(\Bcons(x)\). Conversely, if \(\pi_c(x)<\Bcons(x)\), the selected eligible budget appears in the maximum defining \(Z_\theta(x)\), and its score exceeds \(c\).
\end{proof}

\begin{proof}[Proof of Proposition~\ref{prop:critical_score_pac}]
Condition on \(\mathcal D_{\mathrm{tr}}\), and write
\(n=n_{\mathrm{cal}}\). By assumption, the budget grid and the
release-score procedure are fixed. The calibration sample
\(\mathcal D_{\mathrm{cal}}=(X_1,\ldots,X_n)\) is independent of
\(\mathcal D_{\mathrm{tr}}\) and consists of i.i.d.\ draws from \(P\).
Let \(X\sim P\) be a future request independent of
\(\mathcal D_{\mathrm{tr}}\) and
\(\mathcal D_{\mathrm{cal}}\). Define
$
Z_i=Z_\theta(X_i), Z=Z_\theta(X).
$

Then \(Z_1,\ldots,Z_n,Z\) are i.i.d.\ under this conditioning.
Throughout the proof, \(\mathcal D_{\mathrm{tr}}\) is held fixed.
Probabilities involving \(Z\) are taken over the independent future
request \(X\), while probabilities involving the calibration scores
or quantities computed from them are taken over
\(\mathcal D_{\mathrm{cal}}\). By
Equation~\eqref{eq:critical_equivalence}, every threshold \(c\)
satisfies
\[
R(c)=\Pr\{Z>c\}.
\]
Hence, \(R\) is nonincreasing.

If \(\mathcal K_{\alpha,\delta}=\varnothing\), then \(\widehat c=+\infty\) and
\[
R(\widehat c)
=
\Pr\{Z>+\infty\}
=
0.
\]
Assume that \(\mathcal K_{\alpha,\delta}\neq\varnothing\), and write \(k=k_\star\). Then
\[
\widehat c=Z_{(k+1)}.
\]
Let \(F(z)=\Pr\{Z\leq z\}\), and let \(z_\alpha\) be the smallest value satisfying
\[
F(z_\alpha)\geq1-\alpha.
\]
Thus,
\[
\Pr\{Z\leq z_\alpha\}\geq1-\alpha.
\]
For every \(t<z_\alpha\), minimality gives \(F(t)<1-\alpha\). If \(z_\alpha=-\infty\), then
\[
\Pr\{Z<z_\alpha\}
=
0
\leq
1-\alpha.
\]
Otherwise, for every \(t<z_\alpha\), minimality gives
\[
\Pr\{Z\leq t\}<1-\alpha.
\]
As \(t\) approaches \(z_\alpha\) from below, the events \(\{Z\leq t\}\) increase to \(\{Z<z_\alpha\}\). Therefore,
\[
\Pr\{Z<z_\alpha\}\leq1-\alpha.
\]
Therefore,
\[
\Pr\{Z<z_\alpha\}
\leq
1-\alpha
\leq
\Pr\{Z\leq z_\alpha\}.
\]
We see that
\[
R(z_\alpha)
=
\Pr\{Z>z_\alpha\}
=
1-\Pr\{Z\leq z_\alpha\}
\leq
\alpha,
\]
and
\[
\Pr\{Z\geq z_\alpha\}
=
1-\Pr\{Z<z_\alpha\}
\geq
\alpha.
\]
Let \(N_\alpha\) count the calibration scores that are at least \(z_\alpha\),
\[
N_\alpha
=
\sum_{i=1}^n
\mathbf 1\{Z_i\geq z_\alpha\}.
\]
Each score is at least \(z_\alpha\) with probability
\[
p_\alpha
=
\Pr\{Z\geq z_\alpha\}
\geq
\alpha.
\]
There are \(n\) independent calibration scores. Each score has the same probability \(p_\alpha\) of being at least \(z_\alpha\). Thus, \(N_\alpha\) counts the number of successes in \(n\) independent trials, so
\[
N_\alpha
\sim
\operatorname{Binom}(n,p_\alpha).
\]
Because \(R\) is nonincreasing and \(R(z_\alpha)\leq\alpha\), the event
\[
R(\widehat c)>\alpha
\]
can occur only if
\[
\widehat c<z_\alpha.
\]
Since \(\widehat c=Z_{(k+1)}\),
\[
R(\widehat c)>\alpha
\quad\Longrightarrow\quad
Z_{(k+1)}<z_\alpha.
\]
If the \((k+1)\)-st largest score is below \(z_\alpha\), then no more than \(k\) calibration scores can be at least \(z_\alpha\). Therefore,
\[
Z_{(k+1)}<z_\alpha
\quad\Longleftrightarrow\quad
N_\alpha\leq k.
\]
This also holds for tied scores because \(N_\alpha\) includes scores equal to \(z_\alpha\). 
Because \(p_\alpha\geq\alpha\), \(N_\alpha\) has a success probability at least as large as that of \(Y_\alpha\). Therefore, \(N_\alpha\) is no more likely than \(Y_\alpha\) to have at most \(k\) successes, so
\[
\Pr(N_\alpha\leq k)
\leq
\Pr(Y_\alpha\leq k).
\]
Since \(k\in\mathcal K_{\alpha,\delta}\),
\[
\Pr(Y_\alpha\leq k)
\leq
\delta.
\]
Combining these inequalities with the implication above gives
\[
\begin{aligned}
\Pr_{\mathcal D_{\mathrm{cal}}}
\left\{
R(\widehat c)>\alpha
\right\}
&\leq
\Pr\{N_\alpha\leq k\}\\
&\leq
\Pr\{Y_\alpha\leq k\}\\
&\leq
\delta.
\end{aligned}
\]
Because \(\mathcal D_{\mathrm{tr}}\) was held fixed throughout, this
establishes the stated conditional guarantee.
\end{proof}

\paragraph{Running-maximum projection.}

For each \(b\in\mathcal B^-\), define
\[
\widetilde q_\theta(x,b)
=
\max_{\substack{
a\in\mathcal B^-\\
a\leq b
}}
q_\theta(x,a).
\]
The projected scores are nondecreasing in \(b\).

For \(c\in\overline{\mathbb R}\), define
\[
\widetilde{\mathcal E}_c(x)
=
\left\{
b\in\mathcal B^-:
\widetilde q_\theta(x,b)>c
\right\},
\]
and let \(\widetilde\pi_c\) be the corresponding smallest-eligible
budget policy with FullKV fallback.

If \(\mathcal E_c(x)=\varnothing\), then no original release score
is greater than \(c\), so
\(\widetilde{\mathcal E}_c(x)=\varnothing\) as well.

Otherwise, let
\[
b_0
=
\min\mathcal E_c(x).
\]
For every \(b<b_0\), no budget \(a\leq b\) belongs to
\(\mathcal E_c(x)\), and hence
\[
\widetilde q_\theta(x,b)\leq c.
\]
At \(b=b_0\),
\[
\widetilde q_\theta(x,b_0)
\geq
q_\theta(x,b_0)
>
c.
\]
Therefore,
\[
\min\widetilde{\mathcal E}_c(x)
=
b_0
=
\min\mathcal E_c(x),
\]
and thus
\[
\widetilde\pi_c(x)
=
\pi_c(x).
\]

Let \(\widetilde Z_\theta(x)\) be the critical score computed from
\(\widetilde q_\theta\).
Using the convention \(\max\varnothing=-\infty\),
\[
\begin{aligned}
\widetilde Z_\theta(x)
&=
\max_{\substack{
b\in\mathcal B^-\\
b<\Bcons(x)
}}
\max_{\substack{
a\in\mathcal B^-\\
a\leq b
}}
q_\theta(x,a)\\
&=
\max_{\substack{
a\in\mathcal B^-\\
a<\Bcons(x)
}}
q_\theta(x,a)\\
&=
Z_\theta(x).
\end{aligned}
\]
The running-maximum projection therefore preserves both the
selected budget and the critical score for every threshold.
\section{Secondary Calibration Extensions}
\label{sec:secondary_calibration}

\paragraph{Calibration threshold grid.}
Grid CP and the joint calibration procedure over a finite grid use the prespecified set
\[
\begin{aligned}
\Lambda&=\{0.05,0.06,{\ldots},0.99,0.995,0.999\},\\
|\Lambda|&=97,
\end{aligned}
\]
using exact Clopper--Pearson upper confidence bounds for binomial proportions with a Bonferroni correction~\citep{clopper1934confidence,dunn1961multiple}.
\paragraph{Calibration method details.}
FS-LTT traverses $\Lambda$ in a fixed order, certifying thresholds sequentially using exact Clopper--Pearson bounds for binomial proportions and stopping at the first threshold that is not certified \citep{wiens2003fixed}. Grid CP evaluates all 97 preset thresholds and certifies those whose exact binomial upper confidence bound on underallocation risk is at most $\alpha$; for joint calibration it additionally requires the bound on the 10-point excess-loss risk to be at most $\beta$. Scalar+local PAC adds PAC residual padding based on the upper tail to its predicted budget and rounds up to the smallest budget in $\mathcal{B}^-$ that is at least that value, selecting FullKV if none exists.

\paragraph{Underallocation limit and calibration size.}
Table~\ref{tab:alpha_sweep} traces the critical-score operating point. Panel (a) varies the prescribed risk limit at the full calibration size. Panel (b) varies the number of calibration requests at $\alpha{=}.10$. Every reported size returns a compressed policy in all cells.

\begin{table}[t]
\centering
\apptabfont
\setlength{\tabcolsep}{3pt}
\begin{tabular}{@{}rrrrrrr@{}}
\multicolumn{7}{c}{\textbf{(a) Risk limit $\alpha$ at $n_{\mathrm{cal}}{=}630$}}\\[2pt]
\toprule
$\alpha$ & Budget & UA & OOT & $L{>}10$ & P99 & FullKV sel.\\
\midrule
0.05  & 51.84 & 3.47  & 2.68 & 1.49 & 24.60 & 35.14 \\
0.075 & 44.23 & 5.75  & 4.37 & 2.29 & 33.63 & 26.98 \\
0.1   & 38.86 & 8.06  & 6.17 & 3.05 & 39.14 & 22.33 \\
0.125 & 34.12 & 10.43 & 7.93 & 3.77 & 42.01 & 19.24 \\
0.15  & 30.03 & 12.71 & 9.83 & 4.68 & 45.50 & 17.22 \\
\bottomrule
\end{tabular}
\par\vspace{6pt}
\begin{tabular}{@{}rrrrrrr@{}}
\multicolumn{7}{c}{\textbf{(b) Calibration size $n_{\mathrm{cal}}$ at $\alpha{=}.10$}}\\[2pt]
\toprule
$n_{\mathrm{cal}}$ & Budget & UA & OOT & $L{>}10$ & P99 & FullKV sel.\\
\midrule
100 & 48.76 & 4.61 & 3.54 & 1.83 & 27.42 & 32.03 \\
200 & 42.93 & 6.37 & 4.90 & 2.50 & 34.51 & 25.91 \\
300 & 40.51 & 7.41 & 5.65 & 2.80 & 37.13 & 23.64 \\
500 & 39.47 & 7.80 & 5.99 & 2.96 & 38.47 & 22.87 \\
630 & 38.86 & 8.06 & 6.17 & 3.05 & 39.14 & 22.33 \\
\bottomrule
\end{tabular}
\caption{Critical-score calibration operating points. Panel (a) varies the risk limit. Panel (b) varies the number of calibration requests. The row $\alpha{=}.10$ in (a) and the row $n_{\mathrm{cal}}{=}630$ in (b) are the same operating point.}
\label{tab:alpha_sweep}
\end{table}

\paragraph{Setting and dataset breakdowns.}
Table~\ref{tab:critical_per_setting} reports the pooled critical-score
result at $\alpha{=}.10$ by model--backend setting in panel (a) and by
LongBench dataset in panel (b).

\begin{table*}[!tbp]
\centering
{\apptabfont\textbf{(a) By 8B model--backend setting}}\par\smallskip
\begin{apptabwide}
\begin{tabular}{@{}lrrrrrr@{}}
\toprule
Setting & Budget & UA & OOT & $L{>}10$ & P99 & FullKV sel. \\
\midrule
Llama+FastKV & 39.88 & 8.27 & 6.35 & 2.94 & 39.93 & 24.34 \\
Llama+SnapKV & 40.87 & 8.39 & 6.39 & 3.35 & 45.51 & 23.67 \\
Ministral+FastKV & 36.10 & 7.94 & 6.07 & 2.70 & 32.82 & 19.56 \\
Ministral+SnapKV & 38.60 & 7.64 & 5.89 & 3.21 & 38.31 & 21.76 \\
\bottomrule
\end{tabular}
\end{apptabwide}
\par\medskip
{\apptabfont\textbf{(b) By LongBench dataset}}\par\smallskip
\begin{apptabwide}
\begin{tabular}{@{}lrrrrr@{}}
\toprule
Dataset & Budget & UA & OOT & $L{>}10$ & FullKV sel. \\
\midrule
2WikiMultihopQA & 10.06 & 8.56 & 7.80 & 6.98 & 1.58 \\
GovReport & 99.99 & 0.00 & 0.00 & 0.00 & 99.90 \\
HotpotQA & 7.66 & 5.34 & 4.65 & 4.12 & 1.11 \\
LCC & 34.04 & 18.67 & 13.96 & 7.22 & 2.58 \\
MuSiQue & 7.44 & 5.51 & 4.23 & 2.76 & 1.66 \\
MultiFieldQA & 50.33 & 16.54 & 12.67 & 5.61 & 12.05 \\
MultiNews & 100.00 & 0.03 & 0.03 & 0.00 & 99.93 \\
NarrativeQA & 44.43 & 9.35 & 6.28 & 2.35 & 27.05 \\
PassageCount & 5.05 & 2.84 & 1.62 & 1.21 & 0.00 \\
PassageRetrieval & 5.13 & 0.00 & 0.00 & 0.00 & 0.00 \\
QMSum & 77.62 & 19.95 & 12.44 & 1.42 & 59.20 \\
Qasper & 61.41 & 11.01 & 8.59 & 3.96 & 16.66 \\
RepoBench-P & 42.70 & 15.07 & 12.00 & 5.73 & 5.76 \\
SAMSum & 61.82 & 12.75 & 11.19 & 3.69 & 23.85 \\
TREC & 6.49 & 4.11 & 3.97 & 3.97 & 0.13 \\
TriviaQA & 6.05 & 0.45 & 0.45 & 0.26 & 0.18 \\
\bottomrule
\end{tabular}
\end{apptabwide}
\caption{Critical-score policy at $\alpha{=}.10$, reported (a) by
model--backend setting and (b) by LongBench dataset. Panel (b) is a
stratified dataset evaluation conducted after the main analysis of the marginally calibrated
policy and does not provide a per-dataset guarantee.
P99 is computed within setting and split test cells and is therefore reported only in panel (a).}
\label{tab:critical_per_setting}
\end{table*}
\paragraph{Dataset-identity routing diagnostic.}
As a diagnostic based on benchmark metadata, we evaluate a dataset-identity router. This policy selects each test request's budget from a per-dataset mapping using the stored LongBench dataset identity. The identity is read from benchmark metadata, not inferred from the prompt. The policy performs no per-request adjustment within a dataset. It is an oracle reference. Candidate mappings are constructed from training folds, selected and certified on calibration folds, and evaluated only on held-out test folds. \method{} does not observe dataset identity, and for unseen workloads the identity is undefined (Section~\ref{sec:lodo}). Intervals in Table~\ref{tab:dataset_routing}(a) are pointwise 95\% intervals from 2{,}000 paired bootstrap draws stratified by dataset and clustered by unique request~\citep{efron1994bootstrap}. The rows for budget and event rates use one bootstrap procedure. The tail rows use a separate procedure that differs only in whether random seeds are reused across metrics. The decomposition in Table~\ref{tab:dataset_routing}(b) attributes 78.3\% of the budget difference to the fixed component conditioned on dataset identity. Without observing dataset identity, the critical-score policy recovers 91.8\% of the budget gap between the calibrated fixed policy (90.31\%, Table~\ref{tab:pooled_main_comparison}) and the router. This diagnostic does not establish an advantage over policies that observe dataset identity. The permutation control below tests the contribution of alignment between requests and selected budgets within each dataset.

\begin{table*}[t]
\centering
{\apptabfont\textbf{(a) Routing versus critical-score calibration}}\par\smallskip
\begin{apptabwide}
\begin{tabular}{lccc}
\toprule
Metric & Dataset-identity router & Critical-score PAC & Difference [95\% CI] \\
\midrule
Mean selected budget & 34.26 & 38.86 & $-4.60$ $[-5.25, -3.97]$ \\
UA     & 7.53  & 8.06  & $-0.54$ $[-1.06, 0.00]$ \\
OOT                  & 5.67  & 6.17  & $-0.50$ $[-0.94, -0.07]$ \\
$L > 10$             & 2.80  & 3.05  & $-0.25$ $[-0.50, 0.01]$ \\
P95 score drop       & 2.81  & 3.53  & $-0.72$ $[-1.69, 0.20]$ \\
P99 score drop       & 35.03 & 39.14 & $-4.11$ $[-7.88, -0.70]$ \\
FullKV selection     & 19.27 & 22.33 & $-3.06$ $[-3.61, -2.51]$ \\
\bottomrule
\end{tabular}
\end{apptabwide}
\par\medskip
{\apptabfont\textbf{(b) Decomposition of the routing diagnostic}}\par\smallskip
\begin{apptabwide}
\begin{tabular}{lc}
\toprule
Component & Estimate [95\% CI] \\
\midrule
Between-dataset $B^\star$ variance & 59.26\% $[57.14, 61.61]$ \\
Within-dataset $B^\star$ variance  & 40.74\% $[38.39, 42.86]$ \\
\midrule
Fixed component conditioned on dataset identity & $-3.60$\,pp $[-4.22, -2.98]$ (78.3\%) \\
Component from discrete mapping optimization & $-1.00$\,pp $[-1.12, -0.88]$ (21.7\%) \\
\bottomrule
\end{tabular}
\end{apptabwide}
\caption{Dataset-identity routing diagnostic at $\alpha{=}.10$, pooled over the four 8B model--backend settings. The dataset-identity router selects each budget from a per-dataset mapping using the stored LongBench dataset identity. In (a), differences are computed as the dataset-identity router minus Critical-score PAC. Budget and event rate differences are percentage points, and P95 and P99
differences are score points. Panel (b) gives a descriptive
decomposition of the budget difference from (a).}
\label{tab:dataset_routing}
\end{table*}
\paragraph{Within-dataset permutation control.}
This control measures how much of the allocation reflects request-level information beyond dataset identity. We permute the budgets selected by the frozen release-score profiles across test requests within each model, backend, split, and dataset stratum. Because the calibrated threshold remains fixed, permuting the selected budgets has the same effect as permuting the complete release-score profiles before applying the threshold. We use $1{,}000$ permutations. The permutation preserves the dataset identity, the per-dataset budget distribution, and the exact multiset of selected budgets. Preserving alignment between requests and budgets lowers underallocation by 0.17 percentage points at the same mean budget but does not improve OOT, $L{>}10$, or tail score drops (Table~\ref{tab:permutation_control}). The same requests recur across the 20 overlapping splits, so the permutation distribution may understate uncertainty due to this dependence. We therefore treat the estimated alignment effect as descriptive. Together with the routing diagnostic, this indicates that most of the observed efficiency arises from between-dataset workload structure captured by features available before decoding.

\begin{table}[t]
\centering
\begin{apptab}
\begin{tabular}{@{}lrrrr@{}}
\toprule
Metric & Orig. & Perm. & [P2.5, P97.5] & $p\leq$ \\
\midrule
UA & 8.06  & 8.23  & [8.10, 8.35]   & .003 \\
OOT          & 6.17  & 6.12  & [6.00, 6.24]   & .795 \\
$L{>}10$     & 3.05  & 2.95  & [2.87, 3.04]   & .989 \\
P95 drop     & 3.53  & 3.48  & [3.20, 3.75]   & .613 \\
P99 drop     & 39.14 & 38.52 & [37.42, 39.60] & .867 \\

\bottomrule
\end{tabular}
\end{apptab}
\caption{Within-dataset permutation control at $\alpha{=}.10$, pooled
over the four 8B settings (1{,}000 permutations). Perm.\ is the
permutation mean, and [P2.5, P97.5] denotes the central 95\% interval of the permutation distribution. $p_{\leq}$ is the fraction of permutation draws whose statistic is no greater than the original statistic.}
\label{tab:permutation_control}
\end{table}

\paragraph{Earlier fixed-quota methodological diagnostics.}
The earlier fixed-quota protocol applies the 60/20/20 split separately within each dataset in each of 20 repeats. Each repeat contains 1,890 training, 630 calibration, and 630 test requests per model--backend setting. The canonical protocol instead splits the pooled 3,150 requests without dataset quotas. Table~\ref{tab:score_calibration_grid_fixed_quota} compares release-score models and calibration methods under the earlier fixed-quota protocol. These results are not pooled with the headline estimates. CRC controls expected monotone loss under its assumptions and does not inherit the \(\delta=.05\) statement of Proposition~\ref{prop:critical_score_pac}.

\begin{table*}[!tbp]
\centering
\scriptsize
\setlength{\tabcolsep}{3.2pt}
\resizebox{\textwidth}{!}{%
\begin{tabular}{@{}llrrrrrr@{}}
\toprule
Release-score model & Calibration & Mean selected budget & UA & OOT & $L>10$ & P99 & FullKV selection \\
\midrule
RC & Scalar & 60.12 & 7.39 & 5.16 & 1.34 & 14.32 & 26.63 \\
RC & CRC & 49.06 & 10.16 & 7.29 & 2.64 & 25.58 & 30.04 \\
RC & Grid CP & 62.40 & 6.17 & 4.35 & 1.45 & 16.29 & 37.61 \\
RC & FS-LTT & 56.06 & 7.92 & 5.60 & 1.94 & 20.62 & 33.47 \\
RC & Critical-score PAC & 54.91 & 8.26 & 5.86 & 2.05 & 21.45 & 32.75 \\
\midrule
RC+local & Scalar & 43.12 & 7.37 & 5.48 & 2.09 & 23.86 & 19.15 \\
RC+local & CRC & 34.09 & 10.16 & 7.89 & 3.72 & 40.10 & 19.59 \\
RC+local & Grid CP & 42.23 & 6.30 & 4.92 & 2.45 & 32.09 & 25.64 \\
RC+local & FS-LTT & 38.07 & 8.12 & 6.31 & 3.06 & 36.23 & 22.15 \\
RC+local & Critical-score PAC & 37.69 & 8.32 & 6.46 & 3.11 & 36.59 & 21.87 \\
\bottomrule
\end{tabular}%
}
\caption{Release-score and calibration grid under the earlier fixed-quota protocol. Five unavailable kNN cells are not shown. The Scalar calibration route applies a 0.5-cutoff budget selection with PAC padding to the release scores and is distinct from the Scalar+local PAC baseline of Table~\ref{tab:pooled_main_comparison}.}
\label{tab:score_calibration_grid_fixed_quota}
\end{table*}

\paragraph{Corollary for prespecified groups.}
Let
\[
g:\mathcal X\rightarrow\{1,\ldots,G\}
\]be a grouping rule fixed before calibration and available at deployment. For each group \(j\), let
\[
P_j
=
P(\,\cdot\mid g(X)=j\,)
\] denote the corresponding conditional request distribution. Using only calibration requests in group \(j\), apply Proposition~\ref{prop:critical_score_pac} with miscalibration probability \(\delta/G\) to obtain a threshold for each group \(\widehat c_j\). If group \(j\) has no calibration requests or no certifiable finite threshold, the deployed policy selects FullKV for every request in that group.
Conditional on the group calibration sample sizes, the requests within each group are i.i.d.\ from \(P_j\). Applying Proposition~\ref{prop:critical_score_pac} within each group and taking a union bound gives
\[
\Pr
\left\{
R_j(\widehat c_j)\leq\alpha
\text{ for every }j=1,\ldots,G
\right\}
\geq
1-\delta,
\] where
\[
R_j(c)
=
\Pr_{X\sim P_j}
\left\{
\pi_c(X)<\Bcons(X)
\right\}.
\]
This result covers only groups specified before calibration. It does not apply to groups chosen after examining the calibration or test results, whether those groups are defined by datasets, prompt types, or nearest neighbor regions.  Table~\ref{tab:group_conditional} gives the corresponding empirical diagnostic with six groups under the earlier fixed-quota protocol.

\begin{table}[!tbp]
\centering
\apptabfont\setlength{\tabcolsep}{3pt}
\begin{tabular}{@{}lrrr@{}}
\toprule
Calibration scope & Budget & UA & FullKV fallback \\
\midrule
Marginal & 42.11 & 6.05 & 0.00 \\
Conditional for six groups & 93.96 & 0.92 & 38.10 \\
\bottomrule
\end{tabular}
\caption{Marginal and prespecified calibration for six groups under the earlier fixed-quota protocol. Values are percentages.}
\label{tab:group_conditional}
\end{table}

\paragraph{Secondary loss definitions and confidence allocation.} For threshold \(c\), let \(L_c(x)\) be the excess loss defined in Equation~\eqref{eq:selected_excess_loss}. Define the underallocation indicator
\[
U_c(x)
=
\mathbf 1
\left\{
\pi_c(x)<\Bcons(x)
\right\},
\] and the 10-point excess-loss indicator
\[
I_{10,c}(x)
=
\mathbf 1
\left\{
L_c(x)>10
\right\}.
\]
For \(X\sim P\),
\[
\mathbb E[U_c(X)]
=
R(c),
\qquad
\mathbb E[I_{10,c}(X)]
=
T_{10}(c).
\] For every \(c\in\Lambda\), we compute exact one-sided Clopper--Pearson upper confidence bounds for the Bernoulli losses \(U_c\) and \(I_{10,c}\). Suppose \(J\) risk constraints and the finite threshold set \(\Lambda\) are specified before calibration. The miscalibration probability \(\delta\) is split evenly across the \(J|\Lambda|\) threshold--constraint pairs, so each Clopper--Pearson bound is computed at level \[1 - \frac{\delta}{J|\Lambda|}.\] A union bound then ensures that all \(J|\Lambda|\) upper confidence bounds hold together with probability at least \(1-\delta\). For the main joint calibration, \(J=2\). Thus, there are
\(2|\Lambda|\) bounds, and each has confidence level
\[
1-\frac{\delta}{2|\Lambda|}.
\]
We first keep only the thresholds whose upper confidence bounds satisfy all prespecified risk limits. We then select the remaining threshold with the smallest empirical mean budget on the calibration sample. Because all bounds hold simultaneously, this choice based on the data preserves the stated confidence guarantee.  If no threshold in \(\Lambda\) satisfies all constraints, no compressed operating point is certified. The joint calibration problem is reported as infeasible, and the deployed policy selects \mbox{FullKV} for every request. This procedure checks only the thresholds in the finite set \(\Lambda\) chosen before calibration. In contrast, Proposition~\ref{prop:critical_score_pac} selects a threshold from the observed calibration critical scores, or selects \(+\infty\), without using a fixed threshold grid.
\section{Supporting Experimental Evidence}
\label{sec:appendix_diagnostics}

\subsection{Stable Budget Requirement Diagnostics}
\label{sec:appendix_stable_diagnostics}
Table~\ref{tab:first_safe_vs_stable} compares the two offline training targets under the earlier fixed-quota protocol. A policy trained on $\Bcons$  selects more budget on average but roughly halves the underallocation rate. For requests with nonmonotone task scores across budgets, the first-safe policy underallocates 31.60\% of the time, compared with 5.95\% for monotone scores. \begin{table}[t]
\centering
\scriptsize
\begin{tabular*}{\columnwidth}{@{}l@{\extracolsep{\fill}}rrrrrr@{}}
\multicolumn{7}{c}{\textbf{(a) Offline training target}}\\[2pt]
\toprule
Target& Budget& UA & OOT & $L{>}10$ & P99 & FullKV sel. \\
\midrule
$B^\star$            & 42.11 & 6.05  & 4.72 & 2.42 & 33.31 & 26.48 \\
$B_{\mathrm{first}}$ & 33.21 & 11.34 & 8.11 & 3.40 & 37.97 & 16.16 \\
\bottomrule
\end{tabular*}
\par\vspace{6pt}
\begin{tabular*}{\columnwidth}{@{}l@{\extracolsep{\fill}}rrrrr@{}}
\multicolumn{6}{c}{\textbf{(b) $B_{\mathrm{first}}$ policy by curve non-monotonicity}}\\[2pt]
\toprule
Curve class & Appearances & Budget & UA & OOT & $L{>}10$ \\
\midrule
Monotone     & 39{,}816 & 23.06 & 5.95  & 5.95  & 3.18 \\
Non-monotone & 10{,}584 & 71.38 & 31.60 & 16.26 & 4.23 \\
\bottomrule
\end{tabular*}

\caption{Diagnostics for offline training targets under the earlier fixed-quota protocol. Panel (a) compares policies trained on the stable budget requirement \(B^\star\) and the first-safe budget \(B_{\mathrm{first}}\); P99 is computed within each model--backend--split cell and averaged equally over the 80 cells. Panel (b) reports results for the policy trained on the first-safe budget, stratified by whether the deterministic task-score curve is nonmonotone across budgets.}

\label{tab:first_safe_vs_stable}
\end{table}

\begin{table}[t]
\centering
\scriptsize
\begin{tabular*}{\columnwidth}{@{}rl@{\extracolsep{\fill}}rrrr@{}}
\multicolumn{6}{c}{\textbf{(a) Relabeling of $B^\star$ under margin $\zeta$}}\\[2pt]
\toprule
$\zeta$ & Relabeling & Exact & Within 10\,pp & Mean $B^\star$ & FullKV req. \\
\midrule
0.0 & Baseline     & 100.00 & 100.00 & 22.54 & 4.48 \\
1.0 & Optimistic   & 90.84  & 94.56  & 20.21 & 2.97 \\
1.0 & Conservative & 90.64  & 94.44  & 25.00 & 7.25 \\
2.0 & Optimistic   & 85.12  & 89.82  & 17.97 & 2.07 \\
2.0 & Conservative & 35.05  & 40.11  & 71.65 & 66.45 \\
5.0 & Optimistic   & 77.17  & 81.77  & 12.58 & 0.99 \\
5.0 & Conservative & 4.79   & 9.79   & 99.65 & 98.87 \\
\bottomrule
\end{tabular*}
\par\vspace{6pt}
\begin{tabular*}{\columnwidth}{@{}rl@{\extracolsep{\fill}}rrrrr@{}}
\multicolumn{7}{c}{\textbf{(b) Rebuild of the entire pipeline}}\\[2pt]
\toprule
$\zeta$ & Relabeling & Budget & UA & OOT & $L{>}10$ & P99 \\
\midrule
0.0 & Baseline     & 37.69 & 8.32 & 6.46  & 3.11 & 36.59 \\
1.0 & Optimistic   & 36.81 & 8.23 & 6.97  & 3.32 & 37.29 \\
1.0 & Conservative & 38.97 & 8.40 & 6.04  & 2.95 & 36.34 \\
2.0 & Optimistic   & 36.02 & 8.29 & 7.54  & 3.46 & 38.19 \\
2.0 & Conservative & 74.91 & 7.99 & 1.01  & 0.75 & 5.81 \\
5.0 & Optimistic   & 32.62 & 8.05 & 11.42 & 3.82 & 38.79 \\
5.0 & Conservative & 97.38 & 8.07 & 1.95  & 0.20 & 2.78 \\
\bottomrule
\end{tabular*}
\caption{Sensitivity to the margin variants of Section~\ref{sec:stable_budget_requirement}. Writing $m_b=s_{\mathrm{full}}-s_b-\epsilon$, optimistic relabeling declares a budget safe when $m_b\leq\zeta$ and conservative relabeling requires $m_b\leq-\zeta$. In (a), Exact and Within 10\,pp report the share of requests whose relabeled $B^\star$ matches the baseline exactly or within 10 budget percentage points. Panel (b) rebuilds the labels, the release-score model, the neighbor bank, and the calibrated policy under the earlier fixed-quota protocol, averaged over the 80 cells.}
\label{tab:margin_label_sensitivity}
\end{table}

 Table~\ref{tab:margin_label_sensitivity} studies sensitivity to the performance margin. Panel (a) recomputes only the offline stable budget requirements. Under the earlier fixed-quota protocol, panel (b) recomputes the requirements, refits the release-score model, rebuilds the neighbor bank, and recalibrates the policy. Its baseline row therefore differs from the canonical pooled result in Table~\ref{tab:pooled_main_comparison}. Varying the tolerance relative to FullKV in Equation~\eqref{eq:performance_safety} from 0.01 to 0.05 changes the mean $B^\star$ by only about one percentage point, from 21.86\% to 20.83\%.
\paragraph{Decoding perturbation.}
The diagnostic with five decoding seeds evaluates six budgets near $\Bcons$, rather than the full grid of 20 budgets. The cohort contains 800 originally non-monotone cases and 800 monotone controls matched by frequency. Agreement diagnostics use the full cohort. Local persistence and panel (b) use only the non-monotone cases. The evaluation with the policy fixed covers 6{,}537 test appearances from 1{,}014 unique requests (Table~\ref{tab:seed_perturbation}). These results describe the enriched cohort and do not estimate LongBench-wide prevalence.

A separate diagnostic evaluates the frozen policy using $\Bcons$ labels from 15 decoding seeds at temperature 0.7. Table~\ref{tab:seed15_policy} reports the selected budget and variation in underallocation across seeds. The stored seed cache contains 208 requests, 13 per dataset drawn by stratified random sampling from the 3{,}150-request pool, of which 205 appear in the frozen test folds.

\begin{table}[t]
\centering
{\apptabfont\textbf{(a) Pooled diagnostics}}\par\smallskip
\begin{apptab}
\begin{tabular}{@{}lrr@{}}
\toprule
Diagnostic & Estimate & 95\% interval \\
\midrule
Local non-monotonicity persists & 13.38 & [11.03, 15.71] \\
Stable budget requirement: exact & 25.88 & [23.96, 27.92] \\
Stable budget requirement: within one grid step & 50.94 & [48.52, 53.54] \\
First-safe budget: exact & 39.56 & [37.19, 41.80] \\
First-safe budget: within one grid step & 67.94 & [65.49, 70.33] \\
Frozen-policy UA (original $B^\star$) & 11.92 & [10.19, 13.64] \\
Frozen-policy UA (seed-majority $B^\star$) & 7.50 & [6.28, 8.77] \\
UA difference & 4.42 & [2.82, 6.10] \\
\bottomrule
\end{tabular}
\end{apptab}
\par\medskip
{\apptabfont\textbf{(b) Persistence by setting}}\par\smallskip
\begin{apptab}
\begin{tabular}{@{}lrrr@{}}
\toprule
Setting & Enriched & Persistent & Rate \\
\midrule
Llama+FastKV & 200 & 22 & 11.00 \\
Llama+SnapKV & 200 & 26 & 13.00 \\
Ministral+FastKV & 200 & 35 & 17.50 \\
Ministral+SnapKV & 200 & 24 & 12.00 \\
Pooled & 800 & 107 & 13.38 \\
\bottomrule
\end{tabular}
\end{apptab}
\caption{Diagnostics using five decoding seeds on the balanced enriched cohort. In (b), Enriched and Persistent are request counts. Intervals are pointwise percentile intervals from 2{,}000 dataset-stratified, request-clustered bootstrap draws. Other values are percentages.}
\label{tab:seed_perturbation}
\end{table}
\begin{table}[t]
\centering
\small
\begin{tabular}{rrrr}
\toprule
Mean budget (\%) & \multicolumn{3}{c}{UA across seeds (\%)} \\
\cmidrule(lr){2-4}
& Mean & Min. & Max. \\
\midrule
41.34 & 8.52 & 6.28 & 9.80 \\
\bottomrule
\end{tabular}
\caption{Policy evaluation across 15 decoding seeds at
temperature 0.7. The policy and threshold remain fixed.
Each seed uses the same 3,184 test appearances from
205 distinct requests across settings and evaluation splits.
The budget is averaged over these appearances.}
\label{tab:seed15_policy}
\end{table}
\subsection{Matched Comparison and KV Accounting}
\label{sec:appendix_matched_accounting}
\paragraph{FastKV accounting.}
KV entry accounting across all layers is valid for the two FastKV settings. The table distinguishes measured KV retention averaged across requests from the aggregate ratio of retained entries, which divides total retained entries by total FullKV entries. In Table~\ref{tab:g1_fastkv_accounting}(b), the 0.01-point gap for the 70B setting reflects budget-to-entry rounding. The corresponding SnapKV ledger was excluded because it produced physically impossible retention above 100\%.
\begin{figure}[t!]
\centering
\includegraphics[width=\columnwidth]{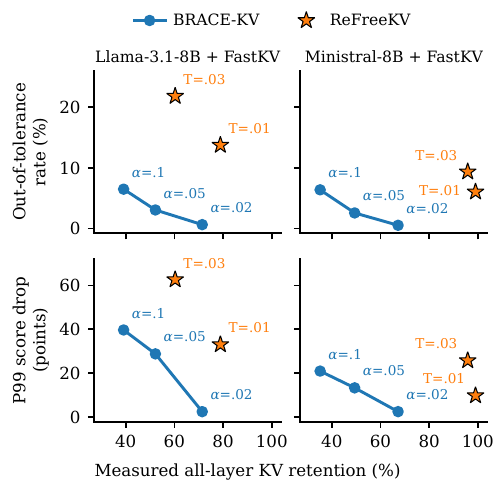}
\caption{\method{} versus ReFreeKV on the common FastKV universes (3{,}069 Llama and 2{,}008 Ministral request appearances). Circles mark the critical-score \method{} policy at risk limits $\alpha\in\{.02,.05,.10\}$, and stars mark the stored ReFreeKV operating points. The $\alpha\in\{.05,.10\}$ points are those of Table~\ref{tab:refreekv_stored_points}(a). Measured KV retention is an outcome rather than a matching variable. Paired differences appear in Tables~\ref{tab:refreekv_paired_differences} and~\ref{tab:refreekv_stored_points}(b).}
\label{fig:refreekv_overlay}
\end{figure}

\begin{table*}[!tbp]
\centering
{\apptabfont\textbf{(a) Canonical 8B FastKV policy accounting}}\par\smallskip
\begin{apptabwide}
\begin{tabular}{@{}lrrrrr@{}}
\toprule
Policy & Budget & Measured retention & Gap & Token-weighted budget & Retained-entry ratio \\
\midrule
Fixed90 & 90.00 & 89.99 & 0.008 & 90.00 & 90.00 \\
Calibrated fixed & 91.63 & 91.62 & 0.008 & 91.64 & 91.67 \\
Grid CP & 42.40 & 42.39 & 0.005 & 39.10 & 39.32 \\
FS-LTT & 38.42 & 38.41 & 0.005 & 35.86 & 36.09 \\
Critical-score PAC& 37.99 & 37.98 & 0.005 & 35.52 & 35.74 \\
Joint-calibrated \method{} & 74.54 & 74.54 & 0.002 & 69.72 & 69.67 \\
\bottomrule
\end{tabular}
\end{apptabwide}
\par\medskip
{\apptabfont\textbf{(b) Audit of KV byte allocation after prefill across scales}}\par\smallskip
\begin{apptabwide}
\begin{tabular}{@{}lrrrrr@{}}
\toprule
Setting & Requests & Measurements & Budget & Tensor-byte retention & Allocated-byte retention \\
\midrule
Llama-3.1-8B + FastKV & 256 & 1{,}585 & 40.64 & 40.64 & 40.64 \\
Ministral-8B + FastKV & 256 & 1{,}597 & 36.09 & 36.09 & 36.09 \\
Mistral-Small-24B + FastKV & 160 & 1{,}068 & 31.22 & 31.22 & 31.22 \\
Llama-3.3-70B + FastKV & 100 & 702 & 35.00 & 34.99 & 34.99 \\
\bottomrule
\end{tabular}
\end{apptabwide}
\caption{FastKV accounting. Panel (a) reports canonical pooled policy accounting for the two 8B FastKV settings. Panel (b) reports a stratified audit of KV-byte allocation after
prefill at batch size one across the 8B, 24B, and 70B settings. Gap is the selected budget minus measured retention in percentage points. The audited budgets in panel (b) were selected by an earlier release-score model; the audit concerns the mapping from configured budget to measured retention.}
\label{tab:g1_fastkv_accounting}
\end{table*}

\paragraph{ReFreeKV comparison details.}
\label{sec:appendix_refreekv}
Table~\ref{tab:refreekv_stored_points}(a) compares the critical-score policy at $\alpha\in\{.05,.10\}$ with the two stored ReFreeKV operating points per model, and Table~\ref{tab:refreekv_paired_differences} reports the paired differences; Figure~\ref{fig:refreekv_overlay} also plots $\alpha{=}.02$. Both methods are evaluated on the same setting, split, and request keys, restricted to requests with native ReFreeKV results: 3{,}069 Llama appearances from 763 request clusters and 2{,}008 Ministral appearances from 509 clusters, over 20 splits each. Intervals are pointwise 95\% intervals from 2{,}000 dataset-stratified paired bootstrap draws clustered by unique request. In point estimates, the critical-score policy retains less KV and has lower OOT and $L{>}10$ rates in all four pairs, and a lower P99 drop in three. For Ministral at $\alpha{=}.05$ versus $T{=}.01$, its P99 drop is higher (13.25 vs.\ 9.72). The intervals exclude zero for retention in all four pairs, for OOT in three, and for $L{>}10$ in the two Llama pairs; every P99 interval includes zero. Operating points are paired by order, not by matched retention. At $\alpha{=}.02$, a compressed threshold is certified in all 20 splits for both models. Table~\ref{tab:refreekv_stored_points}(b) compares Ministral at $\alpha{=}.02$ with ReFreeKV at $T{=}.01$: the critical-score policy retains 31.8 percentage points less KV and has lower OOT and $L{>}10$, while the P99 interval includes zero. We do not claim retention matching or Pareto dominance. Calibrating ReFreeKV's own threshold directly to the same OOT limit, by certifying $T\in\{.01,.03\}$ with Clopper--Pearson bounds and choosing the certified point with the lowest calibration retention, falls back to FullKV in 36 of 40 splits. In the native ReFreeKV runs, all 2{,}560 prompt and token records match, and runs without pruning reproduce FullKV outputs exactly in 37 of 40 Llama cells and 40 of 40 Ministral cells. The three unresolved Llama mismatches are GovReport requests. Excluding them changes neither the direction nor the zero-inclusion of any paired interval.

\begin{table}[t]
\centering
{\apptabfont\textbf{(a) Operating points in the matched comparison}}\par\smallskip
\begin{apptab}
\begin{tabular}{@{}lllrrrr@{}}
\toprule
Model & Method & Point & KV & OOT & $L{>}10$ & P99 drop\\
\midrule
Llama     & \method{} & $\alpha{=}.05$ & 52.21 &  3.03 & 1.61 & 28.76 \\
Llama     & ReFreeKV  & $T{=}.01$      & 78.91 & 13.72 & 3.90 & 33.03 \\
\addlinespace
Llama     & \method{} & $\alpha{=}.10$ & 39.15 &  6.46 & 2.47 & 39.68 \\
Llama     & ReFreeKV  & $T{=}.03$      & 60.33 & 21.79 & 7.46 & 62.67 \\
\addlinespace
Ministral & \method{} & $\alpha{=}.05$ & 49.38 &  2.54 & 1.31 & 13.25 \\
Ministral & ReFreeKV  & $T{=}.01$      & 99.05 &  6.02 & 1.46 &  9.72 \\
\addlinespace
Ministral & \method{} & $\alpha{=}.10$ & 35.20 &  6.35 & 1.88 & 20.90 \\
Ministral & ReFreeKV  & $T{=}.03$      & 95.84 &  9.33 & 3.21 & 25.73 \\
\bottomrule
\end{tabular}
\end{apptab}
\par\medskip
{\apptabfont\textbf{(b) Ministral at $\alpha{=}.02$ minus ReFreeKV at $T{=}.01$}}\par\smallskip
\begin{apptab}
\begin{tabular}{@{}lr@{}}
\toprule
Metric & Difference [95\% CI] \\
\midrule
Measured KV retention & $-31.815$ $[-33.723, -29.994]$ \\
OOT & $-5.523$ $[-7.688, -3.471]$ \\
$L{>}10$ & $-1.062$ $[-2.270, -0.048]$ \\
P99 score drop & $-7.33$ $[-10.00, 1.84]$ \\
\bottomrule
\end{tabular}
\end{apptab}
\caption{ReFreeKV comparison on the common FastKV universes (3{,}069 Llama and 2{,}008 Ministral request appearances from 763 and 509 request clusters). Panel (a) reports the critical-score \method{} policy at $\alpha\in\{.05,.10\}$ and the stored ReFreeKV operating points. KV is directly measured all-layer KV retention. KV, OOT, and $L{>}10$ are percentages, and P99 drop is in score points. Adjacent rows pair operating points by order, not by matched retention; Table~\ref{tab:refreekv_paired_differences} reports their paired differences. Panel (b) reports Ministral \method{} at $\alpha{=}.02$, where a compressed threshold is certified in all 20 splits, minus ReFreeKV at $T{=}.01$, with 95\% request-cluster bootstrap intervals. Negative differences mean less retained KV, lower rates, or smaller score drops for \method{}.}
\label{tab:refreekv_stored_points}
\end{table}

\begin{table*}[t]
\centering
\small
\setlength{\tabcolsep}{4pt}
\resizebox{\textwidth}{!}{%
\begin{tabular}{@{}llrrrr@{}}
\toprule
Model & Operating points & $\Delta$ KV retention & $\Delta$ OOT & $\Delta L{>}10$ & $\Delta$ P99 \\
\midrule
Llama     & $\alpha{=}.05$ / $T{=}.01$ & $-26.70$ $[-28.63, -24.83]$ & $-10.69$ $[-13.13, -8.23]$ & $-2.29$ $[-3.71, -0.91]$ & $-4.27$ $[-34.47, 22.04]$ \\
Llama     & $\alpha{=}.10$ / $T{=}.03$ & $-21.19$ $[-22.91, -19.43]$ & $-15.33$ $[-18.24, -12.47]$ & $-4.98$ $[-6.89, -3.24]$ & $-22.99$ $[-42.59, 0.80]$ \\
Ministral & $\alpha{=}.05$ / $T{=}.01$ & $-49.67$ $[-51.80, -47.64]$ & $-3.48$ $[-5.76, -1.23]$ & $-0.15$ $[-1.70, 1.28]$ & $+3.53$ $[-5.57, 23.43]$ \\
Ministral & $\alpha{=}.10$ / $T{=}.03$ & $-60.64$ $[-62.81, -58.43]$ & $-2.97$ $[-6.18, 0.21]$ & $-1.32$ $[-3.59, 0.65]$ & $-4.84$ $[-29.86, 16.41]$ \\
\bottomrule
\end{tabular}%
}
\caption{Paired differences for the operating-point pairs of Table~\ref{tab:refreekv_stored_points}(a), defined as \method{} with critical-score calibration minus ReFreeKV, with pointwise 95\% intervals from 2{,}000 dataset-stratified bootstrap draws clustered by unique request. Retention, OOT, and $L{>}10$ differences are percentage points, and P99 differences are score points.}
\label{tab:refreekv_paired_differences}
\end{table*}
\subsection{Scale and Backend Replications}
\label{sec:appendix_replications} 
The critical-score and FS-LTT routes were selected after the 8B study and fixed before the 70B experiment. The 70B comparison is therefore a scale replication of two fixed calibration routes, not a post hoc claim that either route dominates (Table~\ref{tab:g3_70b_replication}).

\begin{table*}[!tbp]
\centering
\begin{minipage}[c]{0.58\textwidth}
\centering
{\apptabfont\textbf{(a) 70B replication on five tasks}}\par\smallskip
\apptabfont\setlength{\tabcolsep}{3pt}
\begin{adjustbox}{max width=\linewidth}
\begin{tabular}{@{}lrrrrrr@{}}
\toprule
Policy & KV ret. & UA & OOT & $L{>}10$ & P99 & FullKV sel. \\
\midrule
Critical-score PAC & 35.97 & 7.03 & 4.90 & 2.35 & 19.36 & 21.10 \\
FS-LTT & 36.34 & 6.75 & 4.70 & 2.25 & 19.72 & 21.23 \\
Calibrated fixed & 97.50 & 1.83 & 1.83 & 0.40 & 3.66 & 75.00 \\
\bottomrule
\end{tabular}
\end{adjustbox}
\end{minipage}\hfill
\begin{minipage}[c]{0.38\textwidth}
\centering
{\apptabfont\textbf{(b) Critical-score minus FS-LTT}}\par\smallskip
\apptabfont\setlength{\tabcolsep}{3pt}
\begin{adjustbox}{max width=\linewidth}
\begin{tabular}{@{}lr@{}}
\toprule
Metric & Difference [95\% CI] \\
\midrule
KV retention & $-0.365$ $[-0.448, -0.287]$ \\
UA & $+0.275$ $[0.126, 0.437]$ \\
OOT & $+0.200$ $[0.003, 0.411]$ \\
$L{>}10$ & $+0.100$ $[-0.003, 0.225]$ \\
P99 & $-0.363$ $[-0.751, 0.856]$ \\
\bottomrule
\end{tabular}
\end{adjustbox}
\end{minipage}
\caption{Llama-3.3-70B/FastKV replication on five tasks over 20 pooled splits. KV retention uses stored all-layer KV-entry accounting relative to the same-request FullKV cache. P99 is computed within each test split and averaged across splits. In (b), differences are critical-score minus FS-LTT.}
\label{tab:g3_70b_replication}
\end{table*}

The remaining experiments use separate matched protocols and are not pooled with the four setting 8B result. Table~\ref{tab:ruler_24b_replication} reports the RULER/NIAH and 24B FastKV replications~\citep{hsieh2024ruler, mistral2025mistralsmall24bmodelcard}. Table~\ref{tab:adakv_native_caps} reports offline policy selection over AdaKV's native cap grid.

\begin{table}[!tbp]
\centering
\apptabfont\setlength{\tabcolsep}{1pt}
\begin{tabular}{@{}lrrrrrr@{}}
\toprule
Policy & Budget & UA & OOT & $L{>}10$ & P99 & FullKV sel. \\
\midrule
\multicolumn{7}{@{}l}{\textbf{(a) RULER/NIAH}} \\
Critical-score PAC & 33.92 & 6.76 & 6.15 & 5.39 & 40.33 & 3.41 \\
Grid CP       & 38.69 & 4.51 & 4.09 & 3.50 & 38.66 & 4.86 \\
Fixed90       & 90.00 & 0.49 & 0.44 & 0.25 &  0.13 & 0.00 \\
\midrule
\multicolumn{7}{@{}l}{\textbf{(b) Mistral-Small-24B, 32k context cap}} \\
Critical-score PAC & 32.89 & 7.22 & 5.54 & 2.83 & 29.16 & 19.30 \\
Grid CP       & 37.47 & 5.37 & 4.10 & 2.23 & 25.14 & 21.65 \\
Fixed90       & 90.00 & 5.71 & 4.13 & 0.07 &  3.53 & 0.00 \\
\bottomrule
\end{tabular}
\caption{FastKV replications at additional benchmarks and model scales over 20 pooled splits. Panel (a) reports the RULER/NIAH replication. Panel (b) reports the Mistral-Small-24B replication with a 32k context cap. Budgets and rates are percentages. P99 is a task-score drop in points.}
\label{tab:ruler_24b_replication}
\end{table}

\begin{table}[t]
\centering
\begin{apptab}
\begin{tabular}{@{}lrrrrr@{}}
\toprule
Policy
& Cap proxy
& UA
& OOT
& $L>10$
& P99 drop \\
\midrule
Static 4096
& 53.23 & 11.90 & 9.93 & 1.21 & 13.05 \\
Static 8192
& 76.86 & 7.94 & 6.94 & 0.67 & 8.76 \\
CP fixed cap
& 89.34 & 6.05 & 5.70 & 0.43 & 6.81 \\
Critical-score PAC
& 38.74 & 7.71 & 6.24 & 2.62 & 28.44 \\
FS-LTT
& 39.04 & 7.56 & 6.13 & 2.60 & 28.45 \\
\bottomrule
\end{tabular}
\end{apptab}
\caption{Offline policy selection over the native AdaKV cap grid under
the pooled evaluation protocol. Cap proxy, UA,
performance OOT, and \(L>10\) rates are percentages. Cap proxy is based
on the selected native cap relative to prompt length and does not
represent measured physical KV retention or GPU memory. P99 is the
raw task-score-drop quantile relative to FullKV, computed within each
pooled-split test cell and then averaged across the 20 cells; it is
reported in score points.}
\label{tab:adakv_native_caps}
\end{table}

\paragraph{AdaKV measurements.}
We measure native AdaKV on the 630 test requests from split 0
using Llama-3.1-8B-Instruct, BF16, one B200, and batch size one.
Each request and arm has one measured run.
Compared with the fixed caps, \method{} has lower mean peak
allocated memory but higher maximum allocated memory
(Table~\ref{tab:adakv_runtime}).
Output lengths vary, and generation quality was not evaluated.

\begin{table}[t]
\centering
\small
\setlength{\tabcolsep}{3pt}
\begin{tabular}{@{}lrrr@{}}
\toprule
Policy
& \shortstack{Mean decode\\time (s)}
& \multicolumn{2}{c}{Peak allocated (GiB)} \\
\cmidrule(lr){3-4}
& & Mean & Maximum \\
\midrule
\method{}  & 1.530 & 17.27 & 31.18 \\
Fixed 4096 & 1.433 & 18.86 & 24.10 \\
Fixed 8192 & 1.648 & 21.45 & 26.10 \\
\bottomrule
\end{tabular}
\caption{Native AdaKV measurements on the same 630 requests.
Decode time excludes prefill and policy selection.
Peak allocated memory includes model weights, prefill,
and decoding. Mean and maximum summarize the peak values
across requests.}
\label{tab:adakv_runtime}
\end{table}

\paragraph{Budget weighting.}
Table~\ref{tab:resource_weighting} reports distributions of selected budgets with equal weight for each request and with weight proportional to prompt token count. Weighting requests by their prompt token counts lowers the mean selected budget for Critical-score PAC from 38.86\% to 35.07\%. The critical-score policy selects a 10\% median budget while 22.33\% of requests receive FullKV. \begin{table}[t]
\centering
\begin{apptab}
\begin{tabular}{@{}lrrrrr@{}}
\toprule
Policy & Budget & Token-wt. & Median & P90 & FullKV sel. \\
\midrule
Fixed90 & 90.00 & 90.00 & 90.00 & 90.00 & 0.00 \\
Calibrated fixed & 90.31 & 90.31 & 90.00 & 95.00 & 0.00 \\
Critical-score PAC & 38.86 & 35.07 & 10.00 & 100.00 & 22.33 \\
Joint-calibrated \method{} & 77.42 & 72.10 & 100.00 & 100.00 & 65.06 \\
Joint-calibrated fixed & 96.63 & 96.66 & 95.00 & 100.00 & 45.00 \\
\bottomrule
\end{tabular}
\end{apptab}
\caption{Distributions of selected budgets. Budget is the mean with equal weight for each request, Token wt.\ is the mean weighted by the number of prompt tokens, and Median and P90 are quantiles of the budget selected for each request.}
\label{tab:resource_weighting}
\end{table}

\paragraph{RECOMP serving protocol.} 
\label{sec:recomp_protocol} Table~\ref{tab:recomp_serving} reports a serving replay of 3{,}750 LongBench requests: the 3{,}150 requests of the main pool plus 300 LCC and 300 RepoBench-P requests. The input budgets come from a separate release-score model for RECOMP word budgets (5--95\% of the context words, or the full input). It uses 20 numeric prompt features and an intercept, without dataset identity or neighbor statistics, and is trained on stable requirements computed from offline RECOMP score curves. Training, calibration, and test use 2{,}257, 733, and 760 requests, grouped so that requests sharing a normalized context stay in one split, and the threshold is set on the calibration groups at $\alpha{=}.10$. Using the largest critical score within each group, 53 of the 663 calibration groups exceed the threshold, the largest count that the rule of Section~\ref{sec:order_statistic_calibration} allows at $\delta{=}.05$. Because this policy was fit after the offline results had been examined and the groups need not be independent at the document level, we treat the run as a technical serving replay rather than a calibrated evaluation. The policy assigns a mean input budget of 80.28\% and keeps the full input for 76.19\% of requests. Fixed90 targets 90\% of the context words for every request. After prompt rendering, the two arms send 67.3\% and 89.0\% of the full-input prompt tokens. RECOMP uses the extractive compressor fangyuan/nq\_extractive\_compressor in BF16: it scores sentences by the inner product of mean-pooled query and sentence embeddings, keeps them in score order up to a target of \(\max(1,\lfloor b/100\times W\rfloor)\) words for a context of \(W\) words, and restores the original order. We run Llama-3.1-8B-Instruct with vLLM 0.11.0 on one B200. Each policy uses one trace per arrival condition: a burst and Poisson arrivals at 0.5, 1, and 4 requests per second. The engine permits 256 concurrent sequences and 8{,}192 batched tokens, with a context limit of 131{,}072 tokens. Chunked prefill is enabled, and GPU memory utilization is set to 0.9. Greedy decoding stops at EOS or the dataset token cap, which ranges from 32 to 512.  TTFT is measured from scheduled arrival to first token delivery and includes queueing. ITL is pooled over successive token delivery gaps within requests. Inputs are prepared before replay, so the reported times exclude compression and controller costs.

\paragraph{Prompt-truncation replay.} The author response also reported a replay that applies the per-request budgets of the main critical-score policy, the Llama+FastKV policy of split~0, to all 3{,}150 requests of the main pool, so requests used to fit that policy are included. vLLM does not execute per-request FastKV eviction, so this replay approximates KV retention by prompt truncation: for a prompt of \(N\) tokens and budget \(b\), it keeps the first \(\lfloor k/2\rfloor\) and the last \(k-\lfloor k/2\rfloor\) tokens, where \(k=\min(N,\max(8,\mathrm{round}(Nb/100)))\). Fixed90 applies the same rule with \(b{=}90\), and a FullKV request keeps the whole prompt. The policy assigns a mean budget of 39.77\% and keeps the full prompt for 26.03\% of requests, so the two arms send 31.9\% and 90.0\% of the full prompt tokens. The replay uses the engine settings and arrival conditions of the RECOMP replay except for 2{,}048 batched tokens per step, and within each replay both arms share the same request arrival times. Budget lookup, tokenization, and truncation finish before the trace starts, so TTFT excludes them. Table~\ref{tab:headtail_serving} reports the results. Truncation is not FastKV eviction, and the outputs were not scored, so this replay measures serving cost only.

\begin{table}[t]
\centering
\scriptsize
\setlength{\tabcolsep}{2pt}
\begin{tabular}{@{}lrrrr@{}}
\toprule
Arrival & \shortstack{Throughput\\(req/s)} & \shortstack{Mean TTFT\\(s)} & \shortstack{p99 TTFT\\(s)} & \shortstack{Mean ITL\\(ms)} \\
\midrule
Burst     & 3.31 / 7.04 & 496.69 / 284.19 & 941.50 / 446.95 & 110.43 / 122.20 \\
0.5 req/s & 0.49 / 0.49 &   0.25 / 0.11   &   1.84 / 1.03   &   5.86 / 5.76 \\
1 req/s   & 0.98 / 0.98 &   0.30 / 0.17   &   2.42 / 2.04   &   8.47 / 8.43 \\
4 req/s   & 3.30 / 3.93 & 107.92 / 14.26  & 163.65 / 98.33  & 107.38 / 96.85 \\
\bottomrule
\end{tabular}
\caption{Prompt-truncation replay of the main critical-score policy with vLLM continuous batching on one B200 GPU (Llama-3.1-8B-Instruct, 3{,}150 requests). Each entry shows Fixed90 / \method{}. Truncation keeps the head and tail of each prompt; it approximates, but is not, FastKV eviction. TTFT excludes controller and preprocessing time. We did not score the generated outputs.}
\label{tab:headtail_serving}
\end{table}

\subsection{Workload Shift and Target Calibration}
\label{sec:appendix_shift}
The leave-one-dataset-out (LODO) results exclude the target dataset from release-score fitting, the neighbor bank, and calibration. They are workload shift diagnostics, not consequences of the i.i.d.\ guarantee. Table~\ref{tab:lodo_score_models} compares the three release-score models under this zero-shot protocol. Table~\ref{tab:weighted_lodo} reports the estimated density-ratio weighting under the same protocol, without target labels.

\begin{table*}[!tbp]
\centering
\scriptsize
\setlength{\tabcolsep}{3.2pt}
\resizebox{\textwidth}{!}{%
\begin{tabular}{@{}lrrrr@{\hspace{7pt}}rr@{}}
\toprule
Release-score model & Mean selected budget & UA & OOT  & $L>10$ & P99 & FullKV selection \\
\midrule
Prompt-only RC & 54.51 & 11.32 & 7.89 & 2.52 & 17.58 & 32.52 \\
RC+local (source-$B^\star$ bank) & 41.54 & 22.72 & 16.20 & 4.94 & 26.63 & 12.63 \\
RC+local (distance/density only) & 54.65 & 14.63 & 10.52 & 2.55 & 15.69 & 27.76 \\
\bottomrule
\end{tabular}%
}
\caption{Leave-one-dataset-out diagnostics. All metrics are averages with equal weight over the 1,280 setting, target, and repeat cells. The distance/density variant omits features derived from neighbors' \(B^\star\) values. No shift guarantee is claimed. P99 is computed within each cell before averaging.}
\label{tab:lodo_score_models}
\end{table*}
Calibration using target requests only keeps the source release-score model and neighbor bank fixed and uses target requests only to recalibrate the threshold (Table~\ref{tab:target_calibration}). Paired differences average repeated appearances within unique request clusters before a dataset-stratified bootstrap with 2{,}000 draws. The confidence statement applies separately to each target calibration problem. On the pooled summarization category, recalibration with 100 target requests selects 96.08\% of the FullKV budget at a 4.79\% underallocation rate, and 300 requests select 94.22\% at 7.08\%. Across all 12{,}600 request profiles, descending early stopping requires 16.84 budget evaluations per request on average, a 15.81\% reduction from the full sweep while recovering $B^\star$ exactly.
\begin{table*}[t]
\centering
\small
\begin{tabular*}{\textwidth}{@{\extracolsep{\fill}}lrrr@{}}
\toprule
Metric & Unweighted & Weighted & Difference [95\% CI] \\
\midrule
Mean selected budget & 41.54 & 45.06 & $+3.52$ [3.33, 3.74] \\
UA                   & 22.72 & 20.65 & $-2.07$ [$-2.24$, $-1.90$] \\
OOT                  & 16.20 & 14.94 & $-1.25$ [$-1.41$, $-1.08$] \\
$L{>}10$             &  4.94 &  4.58 & $-0.36$ [$-0.46$, $-0.25$] \\
P95 drop             & 10.22 &  9.29 & $-0.93$ [$-1.15$, $-0.56$] \\
P99 drop             & 26.63 & 24.90 & $-1.73$ [$-2.28$, 0.76] \\
FullKV selection     & 12.63 & 17.44 & $+4.81$ [4.58, 5.04] \\
\bottomrule
\end{tabular*}

\caption{Calibration with estimated weights based on density ratios under the
zero-shot LODO protocol, pooled over the 1{,}280
setting--target--repeat cells. Differences are weighted minus
unweighted, with pointwise 95\% intervals from 2{,}000
dataset-stratified, request-clustered paired bootstrap draws. Ratios
are estimated from 15 features derived from prompts without target labels or
dataset identity. Across cells, the median domain AUC is \(0.979\),
and the median calibration effective sample size is \(172\) of \(738\).
Because the ratios are estimated, the procedure does not inherit the
exact guarantee of weighted conformal calibration with known ratios
\citep{tibshirani2019conformal}. Budgets and rates are percentages;
P95 and P99 are task-score drops in points. The unweighted values weight
cells equally and therefore differ slightly from the zero-shot row of
Table~\ref{tab:target_calibration}, which pools appearances.}
\label{tab:weighted_lodo}
\end{table*}

\begin{table*}[!tbp]
\centering
\begin{apptabwide}
\begin{tabular}{@{}lrrrrrr@{}}
\toprule
Operating point & Budget & UA & OOT & $L{>}10$ & FullKV sel. & Profiled rows \\
\midrule
Zero-shot RC+local (LODO) & 41.52 & 22.78 & 16.22 & 4.89 & 12.63 & 0 \\
Recalibrated, $K{=}30$ & 65.88 & 2.41 & 1.93 & 0.93 & 51.77 & 600 \\
Recalibrated, $K{=}50$ & 59.78 & 3.09 & 2.46 & 1.15 & 45.38 & 1{,}000 \\
Recalibrated, $K{=}100$ & 53.76 & 3.96 & 3.17 & 1.44 & 39.78 & 2{,}000 \\
\midrule
\multicolumn{7}{@{}l@{}}{\apptabfont Paired differences from the zero-shot baseline [95\% CI]} \\
$K{=}30$ & \multicolumn{3}{l}{$\Delta$budget $+24.38$ $[23.72, 25.05]$} & \multicolumn{3}{l}{$\Delta$UA $-20.38$ $[-21.09, -19.68]$} \\
$K{=}50$ & \multicolumn{3}{l}{$\Delta$budget $+18.28$ $[17.61, 18.98]$} & \multicolumn{3}{l}{$\Delta$UA $-19.71$ $[-20.42, -19.04]$} \\
$K{=}100$ & \multicolumn{3}{l}{$\Delta$budget $+12.25$ $[11.57, 12.94]$} & \multicolumn{3}{l}{$\Delta$UA $-18.91$ $[-19.62, -18.22]$} \\

\bottomrule
\end{tabular}
\end{apptabwide}
\caption{Threshold recalibration using only target requests, with the release-score model trained on source datasets and the neighbor bank fixed. Profiled rows equal $K{\times}20$ request--budget evaluations per instance of target calibration. The lower block reports paired differences on each matched request set for each \(K\), so these values are not simple differences of the means in the upper block. The zero-shot row pools all held-out appearances. It therefore differs slightly from the averages with equal weight across cells in Table~\ref{tab:lodo_score_models}.}
\label{tab:target_calibration}
\end{table*}

\subsection{Evaluator Audit}
\label{sec:judge_audit}
\paragraph{Audit strata and controls.}
Using the performance margin $m_b=s_{\mathrm{full}}-s_b-\epsilon$, we define four audit strata: robust safe ($m_b<-2$), near threshold ($-2\leq m_b\leq2$), intermediate OOT ($2<m_b\leq10$), and severe OOT ($m_b>10$). We sample 80 cases from each stratum. We also include 150 positive controls and 30 negative controls. Positive controls pair an original output with a deliberately degraded candidate, whereas negative controls pair an original output with a formatting rewrite that preserves the same meaning. 
Control accuracy is the proportion of control comparisons assigned the expected verdict. For each judge, it is computed from 360 control judgments across the two presentation orders under the AB/BA protocol and from 180 final control verdicts under the protocol that averages the judgments from the two presentation orders and allows ties.

The AB/BA audit tests whether labels produced by LLM judges could replace task scores as the target of the guarantee. Overall control accuracy was 46.9\% for Llama and 43.9\% for Mistral. Across the 300 positive control judgments from individual presentation orders, accuracy was 37.7\% and 35.3\%, respectively. Consistency across presentation orders was 38.4\% and 34.2\%, and both judges showed a strong bias toward the first position (Tables~\ref{tab:judge_audit}(a) and~\ref{tab:judge_strata}(a)). Although exact agreement between the judges was 74.4\%, 258 of the 372 agreements occurred when both judges were sensitive to presentation order. This pattern suggests common positional behavior rather than content evaluation. Only the negative controls, which compare formatting rewrites that preserve the same meaning, showed high consistency across presentation orders. These results do not support replacing task scores with labels produced by LLM judges.

To rule out an artifact of the protocol, we audit the same 500 pairs again using fresh judge calls and a protocol that averages the judgments from the two presentation orders and allows an explicit tie (Tables~\ref{tab:judge_audit}(b) and~\ref{tab:judge_strata}(b)). Bias due to position is substantially reduced, and consistency across presentation orders rises, as expected when directional disagreements are assigned ties. However, Llama still misses more than half of the planted degradations, Mistral returns a tie for most pairs, and Cohen's \(\kappa\) between the judges was \(0.195\)~\citep{cohen1960coefficient}.

Under both protocols, the verdicts are too unreliable to assess semantic equivalence to FullKV. We therefore define \(B^\star\), and hence the guarantee in Proposition~\ref{prop:critical_score_pac}, using task scores. The audit is not used to label data, train or calibrate the policy, or establish the guarantee.

\begin{table}[!tbp]
\centering
\apptabfont
\setlength{\tabcolsep}{1pt}
\begin{tabular*}{\columnwidth}{@{}l@{\extracolsep{\fill}}rr@{}}
\toprule
Statistic & Llama 70B & Mistral 24B \\
\midrule
\multicolumn{3}{@{}l}{\textbf{(a) AB/BA protocol}} \\
Judge calls & 1,000 & 1,000 \\
Output pairs & 500 & 500 \\
First position selected & 57.00 & 58.30 \\
Second position selected & 4.70 & 3.00 \\
Control accuracy & 46.94 & 43.89 \\
Swap consistency & 38.40 & 34.20 \\
\multicolumn{3}{@{}l}{Exact agreement between judges: 74.40\%} \\
\multicolumn{3}{@{}l}{Cohen's $\kappa$ for the two judges: 0.488} \\
\midrule
\multicolumn{3}{@{}l}{\textbf{(b) Averaged judgments with a tie option}} \\
Output pairs & 500 & 500 \\
Swap consistency & 72.00 & 64.80 \\
Position bias & 0.80 & 4.00 \\
Control accuracy & 53.89 & 32.22 \\
Candidate degradation & 28.00 & 10.60 \\
Final \textsc{tie} & 68.60 & 87.00 \\
\multicolumn{3}{@{}l}{Exact agreement between judges: 70.00\%} \\
\multicolumn{3}{@{}l}{Cohen's $\kappa$ for three classes: 0.195} \\
\bottomrule
\end{tabular*}

\caption{Judge audit on 500 output pairs for Llama-3.3-70B and
Mistral-Small-24B. Panel (a) reports the AB/BA protocol. Each judge
evaluates every pair in both presentation orders, yielding 1{,}000
calls per judge. Panel (b) repeats the audit using fresh judge calls,
averages judgments across both presentation orders, and allows an
explicit tie. Each pair receives one final verdict in
\{\textsc{cand}, \textsc{full}, \textsc{tie}\}. Directional
disagreement is resolved to \textsc{tie}. Control accuracy in panel
(b) uses the final verdict. Rates are percentages; Cohen's
$\kappa$ is unscaled~\citep{cohen1960coefficient}.}
\label{tab:judge_audit}
\end{table}

\begin{table*}[!tbp]
\centering
\apptabfont\setlength{\tabcolsep}{3pt}
\begin{tabular}{@{}lrcccc@{}}
\toprule
& & \multicolumn{2}{c}{Llama-3.3-70B} & \multicolumn{2}{c}{Mistral-Small-24B} \\
\cmidrule(lr){3-4} \cmidrule(lr){5-6}
Stratum & $N$ & Degradation & Swap consistency & Degradation & Swap consistency \\
\midrule
\multicolumn{6}{@{}l}{\textbf{(a) AB/BA protocol}} \\
Intermediate OOT & 80  & 3.75 [0.00, 8.75]   & 43.75 [32.50, 53.75]  & 0.00 [0.00, 0.00]  & 27.50 [18.75, 37.50] \\
Near Threshold   & 80  & 2.50 [0.00, 6.25]   & 61.25 [51.25, 71.28]  & 0.00 [0.00, 0.00]  & 58.75 [47.50, 68.75] \\
Negative Control & 30  & 0.00 [0.00, 0.00]   & 93.33 [83.33, 100.00] & 0.00 [0.00, 0.00]  & 86.67 [73.33, 96.67] \\
Positive Control & 150 & 2.67 [0.65, 5.30]   & 18.00 [13.33, 22.70]  & 2.67 [0.65, 5.33]  & 16.00 [11.19, 20.71] \\
Robust Safe      & 80  & 2.50 [0.00, 6.25]   & 43.75 [32.50, 55.00]  & 5.00 [1.25, 10.03] & 40.00 [30.00, 51.25] \\
Severe OOT       & 80  & 12.50 [6.25, 20.00] & 22.50 [13.75, 31.25]  & 1.25 [0.00, 3.75]  & 25.00 [16.25, 35.00] \\
\midrule
\multicolumn{6}{@{}l}{\textbf{(b) Averaged judgments with a tie option}} \\
Intermediate OOT & 80  & 22.50 & 77.50  & 11.25 & 68.75 \\
Near Threshold   & 80  & 3.75  & 77.50  & 1.25  & 86.25 \\
Negative Control & 30  & 0.00  & 100.00 & 0.00  & 100.00 \\
Positive Control & 150 & 44.67 & 66.00  & 18.67 & 53.33 \\
Robust Safe      & 80  & 8.75  & 63.75  & 3.75  & 72.50 \\
Severe OOT       & 80  & 56.25 & 70.00  & 15.00 & 40.00 \\
\bottomrule
\end{tabular}
\caption{Judge results by audit stratum on the same 500 output pairs. Panel (a) reports the AB/BA protocol. Panel (b) reports the protocol that averages judgments from both presentation orders and allows an explicit tie, using fresh judge calls. Degradation is the percentage of pairs whose verdict marks the candidate as worse. In panel (a), the candidate must be judged worse in both presentation orders. Brackets in panel (a) are pointwise 95\% percentile intervals from 2,000 bootstrap draws clustered by source request. Values are percentages.}
\label{tab:judge_strata}
\end{table*}

\subsection{Release-Score Features and Leakage Controls} \label{sec:appendix_evidence_dispersion}  The following settings describe the classifier used in the evaluation without dataset identifiers. It uses 15 prompt features and 54 neighbor statistics. The input has 70 entries after adding the intercept. Neighbor retrieval uses a separate vector with 21 numeric features. We fit all transformations on training data only.  

\paragraph{Text processing.} Let \(C\) be the raw context and \(Q\) be the raw input field. The input field precedes prompt formatting. We extract content tokens with the Python regular expression \[ \texttt{[A-Za-z\_][A-Za-z0-9\_]+|\textbackslash d+}. \] We convert tokens to lowercase and remove the fixed stopwords below. We also remove tokens of length at most one unless they contain only digits. The digit class follows Python's Unicode rules. These content tokens differ from model tokenizer tokens. The stopwords are: \begin{quote} \small a an and are as at be by for from has have he her his in is it its of on or she that the their this to was were what when where which who why with you your \end{quote}  We split \(C\) into paragraphs at blank lines and strip surrounding whitespace. We divide paragraphs longer than 900 characters into blocks of at most 900 characters. We keep shorter paragraphs as separate blocks. We strip each block and discard empty blocks. If no paragraph remains, we process \(C\) directly. If no block remains, we use \(C\) as one block. Character boundaries can split words. Thus, the blocks need not have equal lengths.  Let \(m\) be the number of blocks. We also strip lines from \texttt{C.splitlines()} and remove empty lines. If none remain, we use \(C\) as one line. Let \(N\) be the number of lines and \(\ell_j\) their character lengths. We define \[ \bar\ell=\frac{1}{N}\sum_j\ell_j,\qquad \mathrm{CV}= \frac{\sqrt{N^{-1}\sum_j(\ell_j-\bar\ell)^2}}{\bar\ell}. \] We set \(\mathrm{CV}=0\) when \(\bar\ell=0\). This coefficient uses the population standard deviation.  

\paragraph{Query overlap.} Let \(T(s)\) be the content token list for string \(s\). Let \(V_Q\) and \(V_C\) be the distinct content token sets. Let \(c_Q(t)\) and \(c_i(t)\) count token \(t\) in the query and block \(C_i\). For each block, define \[ w_i= \begin{cases} \dfrac{\sum_{t\in V_Q}\min\{c_Q(t),c_i(t)\}} {\sqrt{|T(C_i)|}}, & |T(C_i)|>0,\\ 0, & |T(C_i)|=0. \end{cases} \] Let \(W=\sum_i w_i\). When \(W>0\), set \(p_i=w_i/W\). Let \(p_{(i)}\) denote these values in descending order. For \(m>1\) and \(W>0\), define \[ H=-\frac{\sum_{i:p_i>0}p_i\log p_i}{\log m}. \] For \(W>0\), define \[ \begin{aligned} M_1&=p_{(1)},\\ M_3&=\sum_{i=1}^{\min(3,m)}p_{(i)},\\ S&=\frac{\min\{r:\sum_{i=1}^{r}p_{(i)}\ge0.8\}}{m},\\ P&=\frac1m\sum_i\mathbf1\{w_i>0\}. \end{aligned} \] We set \(H=0\) when \(m\le1\). When \(m>1\) and \(W=0\), we set \(H=1\). When \(W=0\), we set \(M_1=M_3=P=0\) and \(S=1\). The lexical dispersion is \[ D=\frac{H+S+P+1-M_3}{4}. \] We instead set \(D=1\) when \(V_Q\) is empty or \(W=0\). The structural spread is \[ \begin{aligned} U=\frac13\biggl[ &\min\left\{\frac{\log(1+m)}{\log81},1\right\}\\ +{}&\min\left\{\frac{\log(1+N)}{\log801},1\right\} +\frac{\min\{\mathrm{CV},2\}}2 \biggr]. \end{aligned} \] Table~\ref{tab:release_prompt_features} gives the 15 prompt features in order.  \begin{table*}[t] \centering \small \setlength{\tabcolsep}{4pt} \begin{tabular}{@{}rlp{0.61\textwidth}@{}} \toprule Index & Feature & Definition before scaling \\ \midrule 1 & \texttt{input\_tokens\_full} & Maximum recorded input token count for the same request; NaN if absent. \\ 2 & \texttt{context\_chars} & Character length of the original \(C\), before stripping. \\ 3 & \texttt{context\_tokens\_proxy} & \(|T(C)|\). \\ 4 & \texttt{context\_chunks} & Block count \(m\); one for an empty context. \\ 5 & \texttt{context\_lines} & Line count \(N\); one when no nonempty line remains. \\ 6 & \texttt{context\_paragraphs} & Number of nonempty stripped paragraphs; zero for an empty context. \\ 7 & \texttt{line\_char\_cv} & \(\mathrm{CV}\). \\ 8 & \texttt{query\_coverage} & \(|V_Q\cap V_C|/|V_Q|\); zero when \(V_Q\) is empty. \\ 9 & \texttt{overlap\_entropy\_norm} & \(H\). \\ 10 & \texttt{overlap\_top1\_mass} & \(M_1\). \\ 11 & \texttt{overlap\_top3\_mass} & \(M_3\). \\ 12 & \texttt{support80\_fraction} & \(S\). \\ 13 & \texttt{positive\_chunk\_fraction} & \(P\). \\ 14 & \texttt{lexical\_dispersion} & \(D\). \\ 15 & \texttt{structural\_spread} & \(U\). \\ \bottomrule \end{tabular} \caption{Prompt features in stored schema order. Indices define the vector \(f=(f_1,\ldots,f_{15})\). Content tokens use the lexical rules in this section.} \label{tab:release_prompt_features} \end{table*}  Dataset and sample identifiers locate input token counts in the ledger. They are not classifier inputs in this configuration. The token count does not use output length or task scores. For prompts without query overlap, the default values encode missing query signal.  

\paragraph{Retrieval features.} Let \(f_1,\ldots,f_{15}\) be the unscaled prompt features. The retrieval vector contains the following 21 values in order: 
\[ \begin{aligned} r(x)=(&f_1,f_2,f_3,f_4,f_6,f_5,\bar\ell,f_7,h,\\      &|T(Q)|,|V_Q|,f_8,g,\\      &f_9,f_{10},f_{11},f_{12},f_{13},f_{14},f_{15},\\      &0.6D+0.4U). \end{aligned} \] Here, \(g=\mathbf1\{|V_Q|>0\text{ and }W>0\}\). The header rate is \(h=N^{-1}\sum_j h_j\). We set \(h_j=1\) if line \(j\) ends with a colon. We also set \(h_j=1\) if two conditions hold. The line has one to eight whitespace-separated words. Its uppercase character count is at least \(\max\{3,\lfloor\ell_j/3\rfloor\}\). Otherwise, \(h_j=0\). We identify uppercase characters with Python's \texttt{str.isupper()}. The retrieval vector has its own transformation. It does not reuse the prompt transformation or add 21 classifier inputs.  

\paragraph{Neighbor selection.} Let \(z_x\) and \(z_j\) be standardized retrieval vectors. We compute squared distances as \[ d^2(x,j)=\max\{ \lVert z_x\rVert_2^2+\lVert z_j\rVert_2^2 -2z_x^\top z_j,0\}. \] The maximum removes negative values caused by numerical error. We select \(k=20\) and \(k=80\) neighbors from the training bank. The reported bank contains 1,890 training requests. We do not restrict neighbors by dataset. For a training request, we set its distance to itself to infinity. We select each set with 
\begin{quote} 
\small \texttt{np.argpartition(distances\_squared, kth=k-1)[:k]}. 
\end{quote} 
We do not resolve distance ties with a separate rule based on request identifiers. For smaller banks, the implementation reduces \(k\) to the available neighbor count. Calibration and test requests search the training bank only.  

\paragraph{Neighbor statistics.} Let \(\mathcal N_k(x)\) be the selected neighbors. We express their \(B^\star\) values as percentages. FullKV has value 100. For each \(k\), the first five statistics are the mean, median, and 25th, 75th, and 90th percentiles of \(B^\star\). The next 19 statistics are \[ \begin{aligned} F_k(b)&=\frac1k\sum_{j\in\mathcal N_k(x)} \mathbf1\{B_j^\star\le b\},\\ b&=5,10,\ldots,95. \end{aligned} \] The final three statistics are \[ \begin{aligned} d_{\min,k}&=\min_{j\in\mathcal N_k(x)}d(x,j),\\ \bar d_k&=\frac1k\sum_{j\in\mathcal N_k(x)}d(x,j),\\ \rho_k&=(\bar d_k+10^{-6})^{-1}. \end{aligned} \] Here, \(d(x,j)=\sqrt{d^2(x,j)}\). We concatenate the 27 statistics for \(k=20\) before those for \(k=80\). Any labels used in these statistics come from training requests.  Quantiles use linear interpolation. For sorted values \(a_{(0)},\ldots,a_{(k-1)}\), define \[ \begin{aligned} u&=(k-1)q,\quad i=\lfloor u\rfloor,\quad \gamma=u-i,\\ Q_q&=(1-\gamma)a_{(i)} +\gamma a_{(\min(i+1,k-1))}. \end{aligned} \] For even \(k\), the median is the mean of the two central values.  \paragraph{Imputation and scaling.} We use separate transformations for prompt features, retrieval features, and neighbor statistics. Non-numeric inputs become NaN. For prompt features, we replace missing values with the training column mean. We center by this mean and divide by the filled training column's sample standard deviation.  For retrieval features, we first replace infinite values with NaN. We fill missing values with the training column median. An entirely missing column uses a median of zero. We then compute the mean and sample standard deviation of the filled training column.  Neighbor statistics use the same procedure as retrieval features. We fit their transformation on training statistics computed with each request excluded from its own neighbors. We construct these statistics after fitting the retrieval transformation. Calibration and test requests use the stored transformations.  For each block, the transformation is \[ z_{ij}=\frac{\widetilde x_{ij}-\mu_j}{s_j}. \] Here, \(\widetilde x_{ij}\) is the filled value. All scaling parameters use training data. The sample standard deviation uses denominator \(n-1\). A zero or NaN scale is replaced by one. Infinite scales have no special replacement. The prompt transformation does not replace infinite input values. If a prompt column is entirely missing, its mean remains NaN. The stored field \texttt{base\_median} contains a copy of the mean. The prompt transformation uses \texttt{base\_mean}.  

\paragraph{Classifier fitting.} We concatenate the intercept, 15 standardized prompt features, and 54 standardized neighbor statistics in that order. We fit one logistic classifier for each compressed budget. For class \(c\), the weight is \[ \omega_c=\frac{n}{2\max(n_c,1)}. \] Here, \(n\) is the training size. For each budget, \(n_c\) counts training labels in class \(c\). The L2 penalty is \(0.03\lVert w\rVert_2^2/2\). The penalty excludes the intercept. We use full-batch gradient descent in NumPy. All parameters start at zero. The learning rate is \(0.05\). We run exactly 300 updates. We use neither early stopping nor a convergence tolerance. The optimizer has no random seed. Split \(r\) uses seed \(2026+7919r\).  

\paragraph{Release-score model comparison.}
Table~\ref{tab:release_model_comparison} compares the independent budget classifiers with a shared model that uses the same features, splits, labels, class weighting, number of updates, and calibration. The shared model uses one set of 69 feature coefficients for all budgets and a separate intercept for each of the 19 compressed budgets. It minimizes the mean class-balanced cross-entropy across budgets plus an L2 penalty on the shared coefficients and, after every update, projects the intercepts onto a nondecreasing sequence with the pool-adjacent-violators algorithm. The independent classifiers fit each budget separately and apply the running maximum to the predicted scores. The shared model selects more budget at a similar UA.

\begin{table}[t]
\centering
\small
\setlength{\tabcolsep}{4pt}
\begin{tabular}{@{}lrr@{}}
\toprule
Model & Mean budget (\%) & UA (\%) \\
\midrule
Independent classifiers & 38.86 & 8.06 \\
Shared model             & 44.03 & 8.13 \\
\bottomrule
\end{tabular}
\caption{Release-score model comparison using the same
features and evaluation splits.}
\label{tab:release_model_comparison}
\end{table}

\paragraph{Leakage controls and variation.} The feature transformations, neighbor bank, and classifiers are fixed before calibration. Calibration and test requests never enter the neighbor bank. Their task scores and \(B^\star\) values are not classifier inputs. The pooled evaluation uses 20 splits for each model and backend. Table~\ref{tab:seed_perturbation} reports a separate diagnostic with five decoding seeds. The cohort and local budget sweep limit the scope of that diagnostic. Neither experiment establishes robustness to distribution shift.

\begin{table*}[!tbp]
\centering
\scriptsize
\setlength{\tabcolsep}{2.5pt}
\begin{tabular}{@{}lrrrrrrr@{}}
\toprule
Policy & Budget & UA & OOT & $L{>}10$ & P95 drop & P99 drop & FullKV sel. \\
\midrule
\multicolumn{8}{@{}l}{\textit{Reference policies and offline diagnostic}} \\
Offline $B^\star$          & 22.66 (1.62) & 0.00 (0.00) & 0.00 (0.00) & 0.00 (0.00) & 0.05 (0.08) & 0.85 (0.09)   & 4.43 (0.86) \\
Fixed90                    & 90.00 (0.00) & 7.33 (0.98) & 5.90 (0.77) & 0.47 (0.36) & 1.44 (0.38) & 6.52 (3.90)   & 0.00 (0.00) \\
Calibrated fixed & 90.31 (3.31) & 7.04 (1.86) & 5.76 (1.13) & 0.50 (0.42) & 1.35 (0.50) & 7.52 (5.61)   & 0.00 (0.00) \\
Scalar+local PAC             & 54.28 (4.15) & 6.90 (1.30) & 4.95 (1.06) & 1.40 (0.45) & 1.09 (0.96) & 16.41 (5.98)  & 12.43 (1.34) \\
Length-only     & 67.86 (5.59) & 8.06 (1.77) & 5.72 (1.42) & 1.87 (0.58) & 2.31 (1.89) & 18.76 (5.72)  & 60.38 (7.28) \\
\midrule
\multicolumn{8}{@{}l}{\textit{\method{} calibration routes}} \\
Grid CP                    & 43.47 (3.39) & 6.07 (1.26) & 4.63 (0.97) & 2.38 (0.63) & 0.87 (1.20) & 34.21 (10.71) & 26.26 (3.89) \\
FS-LTT                     & 39.29 (3.06) & 7.86 (1.29) & 6.04 (1.03) & 2.96 (0.65) & 3.24 (2.26) & 38.15 (9.72)  & 22.63 (3.12) \\
Critical-score PAC            & 38.86 (3.00) & 8.06 (1.28) & 6.17 (1.03) & 3.05 (0.67) & 3.53 (2.33) & 39.14 (9.63)  & 22.33 (3.00) \\
\midrule
\multicolumn{8}{@{}l}{\textit{Joint-calibrated policies}} \\
Joint-calibrated fixed     & 96.63 (3.45) & 2.75 (2.73) & 2.56 (2.44) & 0.13 (0.17) & 0.50 (0.56) & 2.56 (2.46)   & 45.00 (50.06) \\
Joint-calibrated \method{} & 77.42 (9.78) & 0.72 (0.62) & 0.55 (0.50) & 0.35 (0.37) & 0.00 (0.00) & 1.64 (5.32)   & 65.06 (13.98) \\
\bottomrule
\end{tabular}
\caption{Pooled LongBench results with standard deviations. Each entry reports the mean (standard deviation) across the 80 cells defined by model, backend, and split. Budgets, event rates, and rates of FullKV selection are percentages; P95 and P99 are task-score drops in points computed within each test cell and then averaged across cells. The standard deviations combine model--backend heterogeneity and split variation and are descriptive statistics, not confidence intervals.}
\label{tab:pooled_full_comparison}
\end{table*}
\subsection{Pooled Baseline and Oracle Diagnostics}
\label{sec:appendix_pooled_diagnostics}
Panel (a) of Table~\ref{tab:pooled_additional_diagnostics} compares the length-only policy with \method{} and the calibrated fixed policy. Panel (b) measures the gap between BRACE-KV and the $B^\star$ oracle using the same test folds and aggregation as the policy results. This oracle is unavailable at deployment.
\begin{table*}[!tbp]
\centering
\scriptsize
\setlength{\tabcolsep}{4pt}
\begin{tabular}[t]{@{}lcc@{}}
\multicolumn{3}{c}{\textbf{(a) Length-only policy minus comparator}}\\[2pt]
\toprule
\shortstack[l]{Difference\\{[95\% CI]}}
& \shortstack{\method{}\\(critical-score PAC)}
& \shortstack{Calibrated fixed} \\
\midrule
Budget & $+29.00\ [27.55, 30.41]$ & $-22.45\ [-23.67, -21.16]$ \\
UA     & $0.00\ [-0.92, 0.96]$   & $+1.02\ [0.17, 1.89]$ \\
OOT    & $-0.45\ [-1.19, 0.33]$   & $-0.04\ [-0.76, 0.72]$ \\
\bottomrule
\end{tabular}%
\hspace{30pt}%
\begin{tabular}[t]{@{}lrrr@{}}
\multicolumn{4}{c}{\textbf{(b) Held-out offline oracle gap}}\\[2pt]
\toprule
Setting
& Mean \(B^\star\)
& \shortstack{\method{} budget\\(critical-score PAC)}
& Gap \\
\midrule
Llama+FastKV      & 23.72 & 39.88 & 16.16 \\
Llama+SnapKV      & 24.19 & 40.87 & 16.68 \\
Ministral+FastKV  & 21.51 & 36.10 & 14.59 \\
Ministral+SnapKV  & 21.22 & 38.60 & 17.37 \\
\midrule
Pooled            & 22.66 & 38.86 & 16.20 \\
\bottomrule
\end{tabular}
\caption{Additional pooled diagnostics. Panel (a) reports the length-only policy minus each comparator (columns); entries are differences in percentage points with 95\% intervals. A positive budget difference indicates that the length-only policy uses more budget. In panel (b), \(\mathrm{Gap}=\text{\method{} budget}-\mathrm{mean}\,B^\star\), and the pooled gap has a 95\% interval of \([15.37,17.02]\). Panel (b) evaluates \(B^\star\) and \method{} on the same held-out test folds using the same aggregation as the policy results. Its \(B^\star\) values may therefore differ slightly from the descriptive statistics for the complete pool in Table~\ref{tab:main_stable_requirement}.}
\label{tab:pooled_additional_diagnostics}
\end{table*}
\subsection{Diagnostics for Joint Calibration Operating Points}
\label{sec:joint_operating_point_diagnostics}

\paragraph{Feasibility across excess-loss limits.}
At \(\beta\in\{.005,.01\}\), no compressed threshold is certified in any of the 80 cells defined by model, backend, and split, so all requests use FullKV. For \(n_{\mathrm{cal}}=630\), the one-sided Clopper--Pearson floor is \(1.30\%\), making \(\beta=.01\) infeasible even with zero observed excess-loss events. At \(\beta=.02\), a compressed threshold is certified in all 80 cells, and the excess-loss constraint is binding in the reported calibration results. This transition is specific to the reported calibration size, threshold grid, and confidence allocation; it is not a universal feasibility boundary for \(\beta\).

\paragraph{Comparison with fixed budgets.}
Table~\ref{tab:joint_fixed_sweep} shows that Fixed80 is the nearest fixed policy whose budget is at least as large as that of the jointly calibrated \method{} policy. Fixed75 is the next lower fixed policy. Relative to Fixed80, the pointwise 95\% intervals for underallocation, OOT, the 10-point excess-loss rate, the worst-5\% mean score drop, and P99 score drop are all below zero. For Fixed85 through Fixed95, the intervals for the 10-point excess-loss-rate difference include zero, so these comparisons do not establish a lower excess-loss rate. 
The comparisons use the canonical pooled test set of 80 cells defined by model, backend, and split. Statistics are computed within each cell and then averaged with equal cell weight. The intervals use paired, dataset-stratified bootstrap resampling clustered by unique request ID and are pointwise rather than simultaneous.
\begin{table*}[!tbp]
\centering
\scriptsize
\setlength{\tabcolsep}{3pt}
\begin{tabular}[t]{@{}lrrrrrrr@{}}
\multicolumn{8}{c}{\textbf{(a) Empirical feasibility and held-out outcomes across excess-loss limits}}\\[2pt]
\toprule
\shortstack[l]{Excess-loss\\limit}
& \shortstack{Certified\\cells}
& \shortstack{All-FullKV\\fallback cells}
& \shortstack{Mean selected\\budget}
& UA & OOT & \(L{>}10\) & P99 \\
\midrule
\(\beta{=}.005\)  &  0 & 80 & 100.00 & 0.00 & 0.00 & 0.00 &  0.00 \\
\(\beta{=}.01\)     &  0 & 80 & 100.00 & 0.00 & 0.00 & 0.00 &  0.00 \\
\(\beta{=}.02\)     & 80 &  0 &  77.42 & 0.72 & 0.55 & 0.35 &  1.64 \\
\(\beta{=}.05\)     & 80 &  0 &  46.09 & 5.15 & 3.93 & 2.09 & 31.55 \\
\(\beta{=}.10\)     & 80 &  0 &  44.32 & 5.74 & 4.38 & 2.27 & 33.33 \\
No tail constraint  & 80 &  0 &  43.47 & 6.07 & 4.63 & 2.38 & 34.21 \\
\bottomrule
\end{tabular}%
\hspace{1.5em}%
\begin{tabular}[t]{@{}lrrcc@{}}
\multicolumn{5}{c}{\textbf{(b) Analytic feasibility across calibration sizes}}\\[2pt]
\toprule
& & & \multicolumn{2}{c}{Affordable count} \\
\cmidrule(lr){4-5}
Split
& \(n_{\mathrm{cal}}\)
& Floor (\%)
& \(\beta{=}.02\)
& \(\beta{=}.01\) \\
\midrule
60/20/20 (reported) &  630 & 1.30 & 1 & --- \\
50/30/20            &  945 & 0.87 & 5 & 0 \\
45/35/20            & 1102 & 0.75 & 7 & 1 \\
40/40/20            & 1260 & 0.65 & 9 & 1 \\
\bottomrule
\end{tabular}
\caption{Feasibility of joint excess-loss calibration.
Panel~(a) reports empirical certification across the 80 cells defined by model, backend, and split. If no compressed threshold is
certified, the policy uses FullKV for every request in that cell.
Mean selected budgets are percentages of FullKV. UA, OOT, and \(L{>}10\) are held-out rates in percent, and P99 is the task-score drop in points. Panel~(b) reports
analytic feasibility as the calibration size varies, holding
\(\delta{=}.05\), \(J{=}2\), and \(\lvert\Lambda\rvert{=}97\) fixed.
\emph{Floor} is the smallest one-sided Clopper--Pearson upper bound
attainable with zero observed events. \emph{Affordable count} is the
largest number of observed excess-loss events that still certifies the
stated value of \(\beta\); a dash denotes infeasibility even with zero
events.}
\label{tab:joint_beta_feasibility}

\vspace{9pt}
\setlength{\tabcolsep}{2pt}
\begin{tabular}{@{}lrrrrrr@{}}
\toprule
\shortstack[l]{Fixed\\policy}
& \shortstack{Budget\\diff.}
& \shortstack{UA diff.\\{[95\% CI]}}
& \shortstack{OOT diff.\\{[95\% CI]}}
& \shortstack{\(L>10\) diff.\\{[95\% CI]}}
& \shortstack{Worst-5\% drop diff.\\{[95\% CI]}}
& \shortstack{P99 drop diff.\\{[95\% CI]}} \\
\midrule
Fixed75 & \(+2.42\)  & \(-11.69\ [-12.37,-11.01]\) & \(-7.50\ [-8.09,-6.87]\) & \(-0.23\ [-0.43,-0.04]\) & \(-3.92\ [-5.81,-1.91]\) & \(-6.13\ [-8.91,-2.55]\) \\
Fixed80 & \(-2.58\)  & \(-10.26\ [-10.90,-9.63]\)  & \(-6.73\ [-7.29,-6.18]\) & \(-0.25\ [-0.46,-0.06]\) & \(-3.31\ [-5.22,-1.31]\) & \(-5.77\ [-8.08,-2.11]\) \\
Fixed85 & \(-7.58\)  & \(-8.68\ [-9.30,-8.09]\)    & \(-6.09\ [-6.60,-5.57]\) & \(-0.12\ [-0.30,0.05]\)  & \(-2.59\ [-4.40,-0.65]\) & \(-5.05\ [-7.40,-1.28]\) \\
Fixed90 & \(-12.58\) & \(-6.61\ [-7.17,-6.05]\)    & \(-5.35\ [-5.86,-4.84]\) & \(-0.12\ [-0.32,0.05]\)  & \(-2.03\ [-3.84,-0.03]\) & \(-4.88\ [-7.38,-1.07]\) \\
Fixed95 & \(-17.58\) & \(-3.71\ [-4.18,-3.28]\)    & \(-3.89\ [-4.34,-3.47]\) & \(-0.14\ [-0.33,0.03]\)  & \(-1.94\ [-3.86,0.12]\) & \(-6.66\ [-8.73,-2.03]\) \\
\bottomrule
\end{tabular}
\caption{Held-out comparison of the jointly calibrated \method{} policy at \(\beta{=}.02\) with Fixed75--Fixed95. Differences are \method{} minus the fixed policy; negative values favor \method{}. Budget and differences in event rates are percentage points, whereas differences in the mean drop for the worst-5\% and in the P99 drop are score points. Intervals are pointwise paired 95\% bootstrap intervals.}
\label{tab:joint_fixed_sweep}
\end{table*}

\end{document}